\documentclass[12pt]{article}

\usepackage[T1]{fontenc}
\usepackage{amsmath}
\usepackage{amssymb}
\usepackage{newtxtext}
\usepackage{newtxmath}
\usepackage{microtype}
\usepackage[a4paper,margin=0.85in]{geometry}
\usepackage{graphicx}
\usepackage{booktabs}
\usepackage[table]{xcolor}
\usepackage{float}
\usepackage[labelfont=bf,font=small]{caption}

\usepackage[numbers,sort&compress]{natbib}
\usepackage{authblk}
\usepackage{titlesec}

\definecolor{ourshade}{RGB}{215,225,250}
\definecolor{linkblue}{RGB}{25,55,110}

\usepackage[
colorlinks=true,
linkcolor=linkblue,
citecolor=linkblue,
urlcolor=linkblue
]{hyperref}

\titleformat{\section}
{\large\bfseries}
{\thesection}{0.6em}{}

\titleformat{\subsection}
{\normalsize\bfseries}
{\thesubsection}{0.6em}{}

\titleformat{\subsubsection}
{\normalsize\bfseries\itshape}
{\thesubsubsection}{0.6em}{}

\titlespacing*{\section}{0pt}{14pt}{6pt}
\titlespacing*{\subsection}{0pt}{10pt}{4pt}
\titlespacing*{\subsubsection}{0pt}{8pt}{3pt}

\makeatletter
\renewcommand{\maketitle}{%
	\begin{center}
		\vspace*{-1.5em}
		
		\hrule height 1.5pt
		\vspace{14pt}
		
		{\LARGE\bfseries
			\@title\par}
		
		\vspace{14pt}
		\hrule height 0.6pt
		
		\vspace{12pt}
		
		{\@author\par}
		
		\vspace{6pt}
	\end{center}
}
\makeatother

\title{Same Glass, Different Risk: Scanner Shift Destabilises Foundation-Model Survival Risk Groups}

\author[1]{Sandeep Manandhar}
\author[2]{Ajay Rajaraman Subramanian}
\author[3]{Julia Liu}
\author[1]{Vaishnavi Putcha}
\author[1]{John S. Jun}
\author[1]{Tilak Pathak}
\author[1]{German Corredor}
\author[1,4]{Anant Madabhushi}

\affil[1]{Wallace H. Coulter Department of Biomedical
	Engineering, Georgia Institute of Technology and
	Emory University, Atlanta, GA, USA}

\affil[2]{School of Electrical and Computer Engineering, Georgia Institute of Technology,
	Atlanta, GA, USA}

\affil[3]{Department of Data and Decision Sciences, Emory University, Atlanta, GA, USA}

\affil[4]{Atlanta Veterans Affairs Medical Center,
	Atlanta, GA, USA}

\date{}

\begin{document}
	
	\maketitle
	
	\begin{abstract}
	\noindent A patient's prognostic risk group should not depend on which scanner digitised their slide. Scanner robustness of pathology foundation models (FMs) is gauged by discrimination or scanner predictability, not by whether a patient's risk group changes. We study HPV-associated oropharyngeal cancer slides digitised on three scanners ($n=303$) and an external cohort scanned on two ($n=243$). Agreement is Cohen's $\kappa$ between a patient's risk groups on two scans of the same slide, at a cutoff fixed on the training scanner. Across thirteen FMs, rescanning silently moves patients across the cutoff, dropping agreement to chance for some FMs with attention-based pooling ($\kappa=0.00$), while the median C-index changes by at most 0.01. An outcome-free, tile-level nearest-neighbour score of scanner bias separates stable from unstable FMs before survival training ($\rho=-0.83$). We fine-tune FMs with low-rank adaptation on TCGA slides under simulated scanner and stain variation, without paired scans or scanner labels. With attention-based pooling, agreement rises for three of five FMs ($\kappa$ from 0.26--0.35 to 0.74--0.80) with small median changes in discrimination. A concept-erasure baseline (LEACE) also raises agreement but needs scanner-labelled data. In the external validation cohort, the adapted Midnight-12k (Verista) raises its five-model ensemble's agreement from 0.41 to 0.83 (0.61--0.84 across training scanners) without retraining or re-thresholding, and its risk groups separate survival (unadjusted) in all six settings. An outcome-free indeterminate band around the cutoff flags 22--25\% of patients, capturing about two-thirds (internal) and 71\% (external) of risk-group changes. Risk-group stability can be measured and improved without outcome data, and should be reported alongside discrimination.\\[2pt]
\end{abstract}

	\section{Introduction}
Pathology foundation models (FMs), large vision transformers pretrained on millions of whole-slide image (WSI)
tiles~\cite{chen2024uni,vorontsov2024virchow,zimmermann2024virchow2,filiot2024phikonv2,karasikov2025midnight}, have become the popular
feature extractors for slide-level prediction: the FM is frozen, its tile embeddings are aggregated into a slide
representation~\cite{ilse2018abmil,song2024panther}, and a lightweight survival head is trained. To stratify patients, the risk score is turned
into a risk group at a cutoff fixed on the development cohort~\cite{altman1994cutpoints}. That cutoff is part of the model: re-estimating it at
a new site requires outcomes the site does not yet have, or the assumption that its case mix matches the development cohort.

Scanner change is one of the most routine sources of domain shift in digital pathology~\cite{stacke2021domainshift,howard2021site}. FM
robustness to it is usually judged by whether the C-index is preserved on the new scanner, or by how strongly scanner or site identity can be
read from the features~\cite{dejong2025unrobust,komen2024batch,pathorob2026}. Neither answers the question that matters once the cutoff is fixed: \emph{if this patient's
slide had been scanned on another device, would they have received the same risk group?} The C-index is invariant to monotone
transformations of the scores, so a uniform shift leaves it unchanged while moving patients across a fixed cutoff; and the scanner can be read
from the features of every FM we tested, so its presence does not identify which models change their risk groups.

We measure this directly on slides whose \emph{same glass} was digitised on several scanners: thirteen public FMs with three aggregators on
an internal oropharyngeal cohort ($n=303$, three scanners), with survival models trained on one scanner and applied with their training
cutoff to the rescans, and 13 encoders on an external cohort ($n=243$, two scanners). Our contributions are threefold.
(1)~We identify a silent failure mode: rescanning moves patients across a fixed cutoff while the C-index barely changes. Cross-scanner
risk-group agreement exposes this failure, and an outcome-free, tile-level scanner-bias measure flags vulnerable encoders before any
survival model is trained.
(2)~We propose a label-free low-rank adaptation on public TCGA slides that restores agreement for three of five encoders. It outperforms
per-slide stain normalisation. Unlike the linear concept eraser that we evaluate as a baseline (LEACE~\cite{belrose2023leace}), it needs
neither scanner labels nor the deployment scanner during training. It matches or exceeds published fine-tunes of the same encoder internally, but not externally. The adapted
Midnight-12k, Verista, transfers to the external cohort without re-thresholding.
(3)~We evaluate an exploratory abstention rule: an indeterminate band around the cutoff, set on the internal cohort and tested on the
external one.
Together, these establish risk-group stability as a property that can be measured before deployment and improved without outcome data,
complementing discrimination in the evaluation of thresholded survival models.

	\section{Related Work}
Pathology FMs~\cite{chen2024uni,vorontsov2024virchow,zimmermann2024virchow2,filiot2024phikonv2,karasikov2025midnight,filiot2025h0mini} are
typically evaluated on frozen-feature benchmarks, with the C-index as the survival metric~\cite{harrell1982cindex} and aggregation by mean
pooling, attention-based multiple instance learning (ABMIL)~\cite{ilse2018abmil} or prototypes (PANTHER)~\cite{song2024panther}. These
benchmarks rarely hold the tissue fixed while changing the scanner, and they evaluate ranking rather than thresholded decisions.

Site and scanner signatures in WSIs can bias downstream models~\cite{howard2021site,stacke2021domainshift}, and FM embeddings remain organised
by medical centre~\cite{dejong2025unrobust,komen2024batch}; PathoROB~\cite{pathorob2026} finds centre signatures in all 20 FMs it benchmarks.
Same-specimen multi-scanner data remove the confound of differing tissue: ScanGen~\cite{carloni2025scangen} measures classifier-logit
variability across six scanners, and PLISM~\cite{ochi2024plism} provides registered tiles across scanners and stains. None of these
evaluates fixed-cutoff survival decisions.

To make FMs robust, recent work goes beyond stain normalisation and colour augmentation~\cite{macenko2009,tellez2019augmentation}
and fine-tunes the FM. Phaet and
Mascaret~\cite{filiot2026phaet} are label-free fine-tunes of Phikon-v2 and Midnight-12k, evaluated with the PathoROB index, which their authors
note does not directly measure robustness for tasks such as survival analysis; SPECTRA~\cite{spectra2026} aligns corresponding regions of
PLISM slides across scanners and stains; and B{\o}e et al.~\cite{boe2025dora} adapt Phikon and Virchow2 with DoRA and evaluate overall
survival across datasets in which tissue, staining and scanner change together.

Closest to our work, Henriksen et al.~\cite{henriksen2026clinical} train colorectal cancer outcome models on frozen FMs with contrastive and
consistency losses between paired scans; on an external trial scanned on five scanners, the share of patients keeping their predicted class
rose from about 75--91\% to above 93\% for six of eight FMs. We study models developed on a single scanner without paired scans, where
agreement can fall to chance while the C-index is unchanged, adapt the encoder without labels or paired scans, and use time-to-event
endpoints, chance-corrected agreement and a screen computed before any survival model is trained.

	\section{Methods}
\subsection{Data}
The internal cohort has 309 patients with oropharyngeal carcinoma and one H\&E slide each; the same glass was scanned on Ventana, Philips and Hamamatsu
scanners. We analyse the 303 patients with follow-up (disease-free survival, DFS: 95 events; overall survival, OS: 75; full follow-up). The external cohort has 243 patients
from a second institution; each glass slide was scanned on Philips and Ventana scanners (DFS 62 events and OS 50 over full follow-up; 53 and 39 within five years horizon). DFS is recurrence (local, regional or distant) or death from any cause, whichever came first;
times are measured from diagnosis. Both cohorts are
HPV-associated (internal: HPV-positive; external: p16-positive), and DFS is the primary endpoint
(Table~\ref{tab:cohort}).

\subsection{Encoders and survival models}
\paragraph{Encoders.}
We evaluate thirteen public pathology FMs without adaptation: seven vision encoders (UNI2-h~\cite{chen2024uni}, Phikon-v2~\cite{filiot2024phikonv2},
Virchow2~\cite{zimmermann2024virchow2}, H-optimus-0~\cite{hoptimus0}, H-optimus-1~\cite{scalbert2026hoptimus1}, Midnight-12k~\cite{karasikov2025midnight},
H0-mini~\cite{filiot2025h0mini}), three vision--language models (CONCH v1.5~\cite{lu2024conch}, KEEP~\cite{zhou2024keep}, MUSK~\cite{xiang2025musk}) and
three published robustness fine-tunes. Two are label-free and, like ours, need no paired scans: Phaet of Phikon-v2 and Mascaret of
Midnight-12k~\cite{filiot2026phaet}. SPECTRA of Midnight-12k~\cite{spectra2026} is trained on registered scans of the same tissue on several
scanners and serves as a paired-scan reference. An ImageNet~\cite{deng2009imagenet} ResNet50~\cite{he2016resnet} serves as a non-pathology reference. Tiles are extracted with
TRIDENT~\cite{zhang2025standardizing} and cover 112\,$\mu$m (224 px at 0.5\,$\mu$m/px; on the Hamamatsu scanner, whose 20$\times$ level has
0.44\,$\mu$m/px, 254 px resized to 224 px). CONCH v1.5 uses its native 448 px input, from 512 px tiles (256\,$\mu$m). A slide gives 7.2--7.4k tiles per scanner (median); tiles are not co-registered across scanners.

\paragraph{Aggregators.}
Each survival model has two parts: an aggregator pools a slide's frozen tile features into one slide representation, and a survival head
maps that representation to a risk score. We use three aggregators. The primary one, chosen before the analysis, is ABMIL~\cite{ilse2018abmil}
with gated attention (hidden size 256, dropout 0.25). Its discrete-time survival head predicts survival probabilities over four time intervals
(quartiles of the uncensored training times), and the risk score is the negative sum of these probabilities. It is trained with the
discrete-time survival negative log-likelihood~\cite{zadeh2021bias}: for a patient whose event falls in interval $k$, the likelihood is the
probability of surviving intervals $1$ to $k-1$ and having the event in interval $k$; for a patient censored in interval $k$, it is the
probability of surviving intervals $1$ to $k$. ABMIL is trained with AdamW (learning rate: $10^{-4}$, weight decay: $10^{-4}$) for up to 30
epochs, keeping the epoch with the best validation C-index on the training scanner. Mean pooling and PANTHER~\cite{song2024panther}
(16 prototypes) are each followed by a linear Cox head~\cite{cox1972regression}, trained on the same folds and with the same cutoff rule
as ABMIL (details in Sec.~\ref{app:adapt}). Because ABMIL has a discrete-time head and the other two a Cox head, a comparison across aggregators compares whole aggregation pipelines.

\paragraph{Training and cutoff.}
Each model is trained on one scanner of the internal cohort with 5 repeats of 5-fold patient-level cross-validation, stratified by DFS event, and every test patient is scored by the fold
model that did not see them. Within each training fold, 20\% of the patients (stratified by DFS event) form a validation set used only to select the epoch; the time intervals of the survival head, the cutoff and the score SD come from the remaining training patients. A fold model's cutoff is the median risk score of its training patients on the training scanner. It is never re-estimated on a new scanner
or cohort. The median is a benchmark cutoff, not a clinically validated threshold, so a change across it is a change in assigned risk group rather than in care. We save every fold model with its cutoff and the training mean and SD of its scores.

\subsection{Measuring risk-group stability}
\label{sec:agreement}
A fold model calls a patient high risk if the score is above its cutoff. The two calls for a patient \emph{agree} if the same fold model gives the same risk group
on the training-scanner scan and on the rescan. We summarise agreement with Cohen's $\kappa$~\cite{cohen1960kappa} as the median over 12
internal settings (2 endpoints $\times$ 3 training scanners $\times$ 2 new scanners; external cohort: Sec.~\ref{sec:extval}), with 95\% confidence intervals from a patient-level
bootstrap; the $\kappa$ of an encoder refers to the survival models built on its features. The \emph{flip rate} is the share of patients whose group changes between
the two scans. As a reference level we use the \emph{training-noise} $\kappa$, the agreement between models trained on different cross-validation repeats and scored on
the same scan. To compare scores across models, the score $s$ of a fold model is standardised to a \emph{margin}
\begin{equation}
m=\frac{s-c}{\sigma},
\end{equation}
centred at the model's cutoff $c$, with $\sigma$ the standard deviation of its training-patient scores. The \emph{risk shift} $|\Delta|$ is the absolute mean change
of $m$ from the training scanner to the new scanner, as the median over settings. We also report the C-index~\cite{harrell1982cindex}, the log-rank test
(Benjamini--Hochberg FDR~\cite{benjamini1995fdr} over the settings of each encoder) and the Cox hazard ratio of the risk group. Further details are in
Sec.~\ref{app:stats}.

\subsection{Outcome-free scanner-bias screen}
\label{sec:screen}
We expect a survival model to be more stable under rescanning when the new scanner leaves a slide's tiles in the same neighbourhoods of the embedding space. We measure this with a
\emph{kNN scanner bias} that needs only tiles and their scanner of origin, no outcomes. From each of the $S=3$ scans of every internal slide we sample 64 tiles, 8 of them as queries $Q$. For a query $q$ from
scanner $s(q)$, let $N_k(q)$ be its $k=10$ nearest tiles (cosine similarity) among the tiles of \emph{other} patients; excluding the query's own patient avoids matching
identical tissue. The bias is
\begin{equation}
B=\frac{1}{|Q|}\sum_{q\in Q}\frac{f(q)-1/S}{1-1/S},\qquad
f(q)=\frac{1}{k}\sum_{j\in N_k(q)}\mathbf{1}\left[s(j)=s(q)\right],
\end{equation}
so $B=0$ at chance and $B=1$ when all neighbours come from the query's scanner. We compute it on same-glass scans, which balance the tissue
across scanners. As comparators we use linear scanner probes (on tiles and on slide means), the slide-mean offset between scanners,
same-patient retrieval across scanners, and the \emph{embedding drift} under simulated scanner and stain change ($1-\cos$ between a tile's
embedding before and after the change; Sec.~\ref{app:stats}). Each measure is related to an encoder's agreement by Spearman's $\rho$ across
encoders, with a 95\% bootstrap CI over encoders (Table~\ref{tab:screen}).

\subsection{Stain normalisation}
\label{sec:stain}
Macenko normalisation~\cite{macenko2009} serves two purposes: it builds the canonical view that the student is trained to align to in our
adaptation, and it provides a test-time baseline that normalises each slide before the unchanged encoder (one stain estimate per slide from
16 evenly spread tiles). Our adapted encoders run on raw tiles, without stain normalisation at test time (details in Sec.~\ref{app:adapt}).

\subsection{Linear concept erasure}
\label{sec:leace}
The scanner of origin is linearly decodable from every encoder's tiles (Table~\ref{tab:screen}), and with ABMIL, shifting a slide's tiles
along the mean offset between two scanners reproduces 77--100\% of the score shift of a real rescan, whereas random offsets of the same size
have little effect (Sec.~\ref{app:offset}). Removing the linear scanner signal from the features, with the encoder unchanged, is therefore the
cheapest alternative to adapting the encoder. Batch correction of
deep features such as ComBat~\cite{murchan2024combat} estimates a location and scale shift per batch and therefore needs samples from every
batch, including the deployment scanner; its location adjustment is the test-time re-centring evaluated in Sec.~\ref{sec:adapt_results}. We
instead use least-squares concept erasure (LEACE)~\cite{belrose2023leace}, a closed-form eraser fitted on scanner-labelled internal tiles that
removes only the directions carrying the scanner label: after erasure, no linear classifier predicts the scanner better than chance on the
fitting data, at the least mean-squared change to the features.
For tile features $x$ with mean $\mu$, the eraser is $r(x)=x-P(x-\mu)$, where $P$ is an oblique projection of rank $S-1=2$ computed from the
covariance of the features and their cross-covariance with the scanner label. It is fitted on the screen's 64 tiles per scan of the
internal slides, uses no outcome, and is applied to every tile before aggregation; the survival models are retrained on the erased internal
features with the unchanged protocol. Internally, the eraser is cross-fitted over two halves of the patients, outside the survival cross-validation; the internal result is therefore transductive, as a test patient's tiles (but no outcomes) can enter the eraser applied to training patients. For the external cohort it is
fitted once on all internal patients, frozen, and applied without access to external slides (details in Sec.~\ref{app:leace}).

\subsection{Label-free adaptation by teacher--student distillation}
\label{sec:adapt}
\begin{figure}[!t]
\centering
\includegraphics[width=0.9\textwidth]{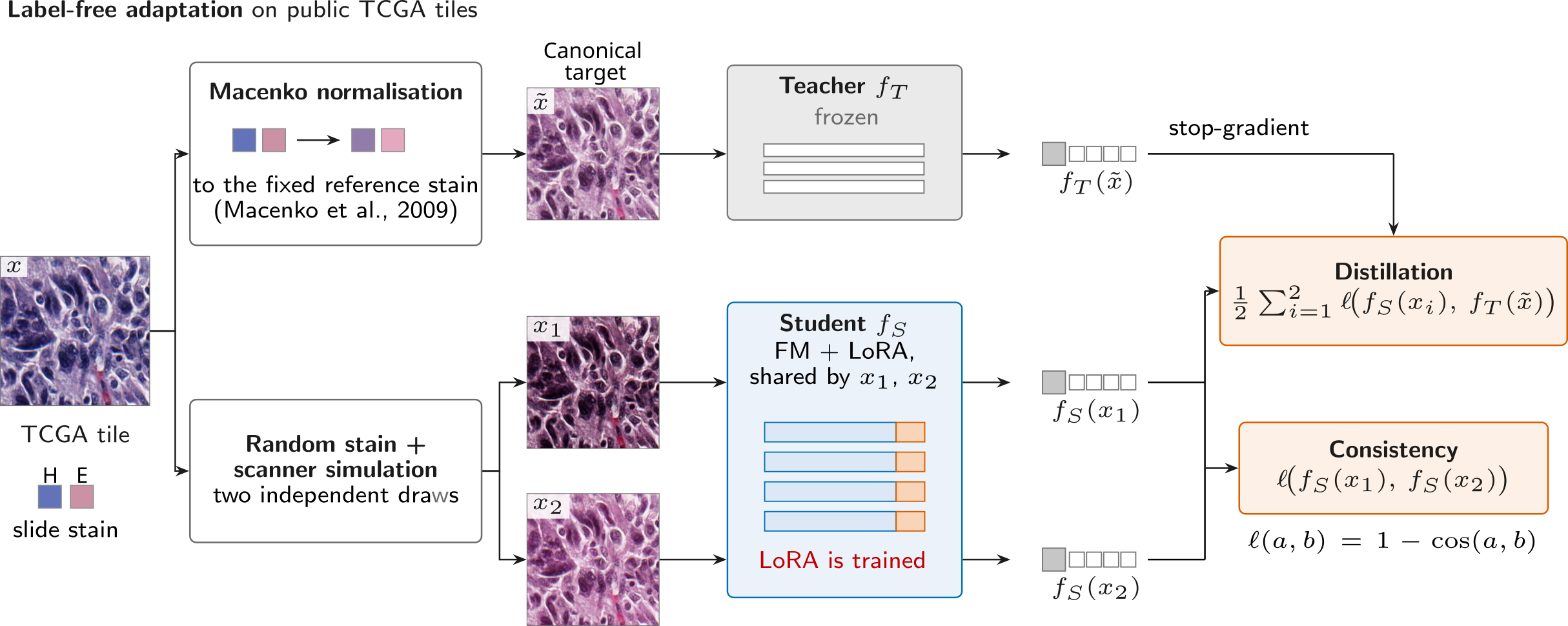}
\caption{Label-free adaptation. Each public TCGA tile $x$ gives three views: two independent draws of simulated stain and scanner change ($x_1,x_2$) and the Macenko-normalised canonical view $\tilde{x}$, the target. The frozen teacher (the original encoder) embeds $\tilde{x}$; the student (the encoder with trainable LoRA adapters) embeds $x_1$ and $x_2$. The distillation term pulls the student's features of each augmented view towards the teacher's features of $\tilde{x}$; the consistency term makes the student's features of $x_1$ and $x_2$ agree.}
\label{fig:method}
\end{figure}
An encoder is robust to the scanner if a tile is mapped to the same, or a nearby, feature regardless of which scanner produced it. We train a student copy of the encoder on public tiles with simulated
stain and scanner variation to reproduce the features that the original encoder maps to the canonical view (Fig.~\ref{fig:method}).

\paragraph{Student and teacher.}
The student is the FM with LoRA~\cite{hu2022lora} adapters (rank 16, $\alpha=32$, dropout 0.05) on the attention and MLP layers of every block; only the adapters are trained.
The teacher is the same FM with the adapters switched off, so the student is distilled~\cite{hinton2015distilling} from a frozen copy of itself. Anchoring the student to the original encoder keeps it
close to the original representation while it learns to ignore stain and scanner.

\paragraph{Data and views.}
We extracted 189,658 tiles (256 px, 0.5\,$\mu$m/px) from 636 public TCGA~\cite{weinstein2013tcga} slides of six cohorts (bladder, cervix, soft tissue, skin, thyroid, endometrium), with no head and neck
slides, labels, institutional data or paired scans. Each tile gives three pixel-aligned views. The two \emph{augmented views} $x_1,x_2$ simulate stain and scanner variation: the tile's stain is changed at random (with probability 0.5
replaced by that of another training slide), and a scanner simulation then randomly perturbs the colour matrix, white balance and gamma, and adds blur or
sharpening, noise and JPEG compression. The \emph{canonical view} $\tilde{x}$ is the tile normalised to the
fixed reference stain (Sec.~\ref{sec:stain}); it is the target that the student learns to match. Details are in Sec.~\ref{app:adapt}.

\paragraph{Loss and training.}
Let $f_S$ and $f_T$ be the student and teacher, $f^{u}$ their output for $u\in\{\text{CLS},\text{token}\}$ (the CLS embedding and the patch tokens, compared token by token), and
$\ell(a,b)=1-\cos(a,b)$. The loss is
\begin{equation}
\mathcal{L}=\sum_{u}\lambda_u\Big[\underbrace{\tfrac12\sum_{i=1}^{2}\ell\big(f_S^{u}(x_i),\,f_T^{u}(\tilde{x})\big)}_{\text{distillation}}
+\underbrace{\ell\big(f_S^{u}(x_1),\,f_S^{u}(x_2)\big)}_{\text{consistency}}\Big],
\end{equation}
with $\lambda_{\text{CLS}}=1$ and $\lambda_{\text{token}}=0.5$. We train for 4,000 steps with batch size 48 and learning rate $10^{-4}$.
The adapters are then merged into the weights, and the encoder enters the same pipeline as the base encoders. We adapt five encoders (UNI2-h, Phikon-v2, H-optimus-1, H0-mini and Midnight-12k), each with three random seeds. Unless stated otherwise,
we report the first run; Table~\ref{tab:seeds} reports all three. The adapted Midnight-12k is Verista. An ablation of the stain-normalised target is in Sec.~\ref{app:adapt}.

\subsection{Indeterminate band and external validation}

\paragraph{Indeterminate band.}
Patients within $w=0.25$ training-score standard deviations of the cutoff ($|m|<0.25$) on the scan in hand are reported as indeterminate; where stated, agreement is then computed on the remaining patients. We set $w$ on the internal
benchmark of Verista, so only the external result is out of sample. The width $w=0.25$ is slightly above the typical scanner-induced change of a patient's margin (robust SD 0.14--0.21 for the six encoders with stable risk groups), and the share of calls that flip falls from 42\% for
$|m|<0.1$ to 13\% for $0.25\le|m|<0.5$ (Table~\ref{tab:band}).

\paragraph{External validation with a majority-vote ensemble.}
\label{sec:extval}
Models trained on the internal scanners are applied to the external cohort without retraining or re-thresholding. For each internal training scanner, the five fold models of the
first repeat form an ensemble. Each model calls the patient with its own training cutoff, and the risk group is the majority of the five calls; the
ensemble margin, used for the indeterminate band, is the mean of the five margins, and the ensemble score for the C-index is the mean of the patient's
percentile ranks under the five models within the external cohort. The sign of the mean margin disagreed with the majority vote for 3\% of Verista's patients (at most 7\% in a setting). Over the 6 settings (3 training scanners $\times$ 2 external scanners) we report, for the ensemble, the
share called high risk, the C-index, the log-rank test, and the Cox hazard ratio of the risk group, unadjusted and adjusted for stage,
age and sex (166 complete cases), censored at five years. Agreement compares a patient's Philips and Ventana calls, so it has one value per training
scanner. The primary $\kappa$ is that of the ensemble, with a 95\% patient-bootstrap CI, reported per training scanner and as the median over
the 3 training scanners; the $\kappa$ of the individual fold models (median over the five models, then over training scanners) is secondary and is used where stated. As sensitivity analyses we add smoking status (ever vs never) and impute the missing covariates for all 243 patients by chained equations~\cite{vanbuuren2011mice}, pooling the estimates with Rubin's rules~\cite{rubin1987mi} (Table~\ref{tab:mi}). 

	\section{Results}
\subsection{Risk groups change on rescans, the C-index barely does}
\begin{figure}[!t]
\centering
\includegraphics[width=\textwidth]{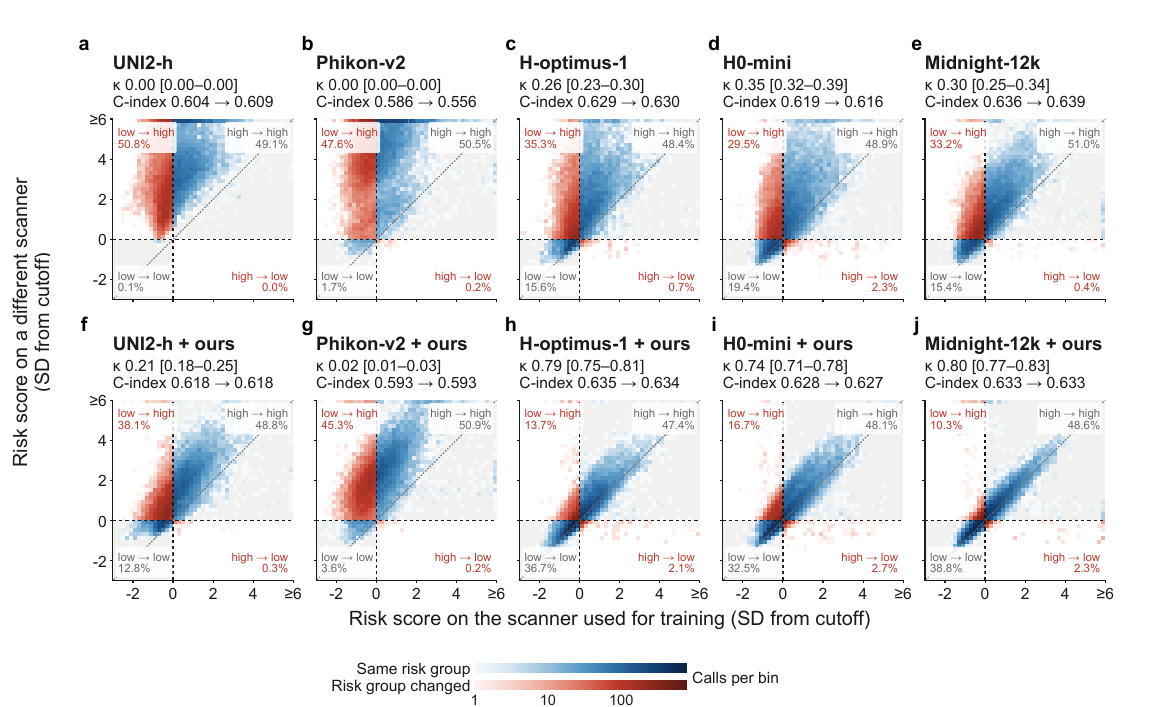}
\caption{Same glass, different risk group (internal cohort, ABMIL). Top row: public FMs; bottom row: the same encoders after the adaptation. Each call is one held-out patient scored by a fold model on its training scanner ($x$) and on a new scanner ($y$); axes show the margin, so the cutoff is $0$ on both (18,180 calls per panel, binned; darker = more calls). Blue bins keep their risk group, red bins change it; corner numbers: share of calls per quadrant; dotted diagonal: identical score on both scans. Subtitles: $\kappa$ (95\% CI) and C-index on the training $\rightarrow$ new scanner, each the median over the 12 settings (so their difference is not the median paired change $\Delta$C of Table~\ref{tab:ccf}).}
\label{fig:fail}
\end{figure}

Rescanning the same glass moved many patients into a different risk group, yet left the C-index unchanged: a discrimination-based
evaluation would have rated every encoder robust (Table~\ref{tab:ccf}, Fig.~\ref{fig:fail}; all 19 encoders in Fig.~\ref{fig:allenc}).
Agreement ranged from $\kappa=0.00$ for UNI2-h and Phikon-v2 to 0.80 for the vision--language FM CONCH v1.5. For ten of the thirteen
public FMs it was below the agreement between models from different training repeats on the same scan (training-noise $\kappa$
0.51--0.71).
The cause is a systematic shift. On the new scanner, scores moved upward for every public FM, so that 55--100\% of patients were called
high risk (median over settings; about 50\% on the training scanner); for UNI2-h
(median shift 3.4 training-score SD) and Phikon-v2 (4.3 SD) nearly every patient became high risk. Because the shift moves all patients
together, ranking is preserved (median paired C-index change at most 0.009 per encoder; single settings $-0.05$ to $+0.03$).
The failure does not depend on the cutoff: UNI2-h and Phikon-v2 stayed at $\kappa\leq0.01$ at every quantile of the training scores
from 25 to 75\% (Table~\ref{tab:thr}). It does depend on the aggregator: with mean pooling and PANTHER, agreement falls less (UNI2-h $\kappa$ 0.31 and 0.35, against 0.00 with ABMIL; Table~\ref{tab:aggregators}, Figs.~\ref{fig:fail_mean} and~\ref{fig:fail_panther}).

\begin{table}[!tbp]
\centering
\caption{Internal cohort ($n=303$, ABMIL): survival models trained on one scanner, applied with their training cutoff
to the same glass on the other two (12 settings; Sec.~\ref{sec:agreement}). C own: C-index range on the training scanner; $\Delta$C: median
C-index drop from the training to the new scanner (positive: lower on the new scanner); $|\Delta|$: median risk shift (training-score SD); $\kappa$: agreement of a patient's risk groups on the
two scans, median over settings (95\% patient-bootstrap CI); flip \%: patients whose risk group changes (100 minus raw agreement); noise:
training-noise $\kappa$ between CV repeats on the same scan; Sig.: settings with significant separation on the new scanner (log-rank,
BH-FDR $<0.05$). Bold: best per column ($\Delta$C, within $\pm0.02$ for every encoder, has none). VLM: vision--language model.
$^\dagger$Published robustness fine-tunes.}
\label{tab:ccf}
\scriptsize
\setlength{\tabcolsep}{5pt}
\begin{tabular}{@{}lccccccc@{}}
\toprule
 & \multicolumn{2}{c}{Discrimination} & Shift & \multicolumn{3}{c}{Risk-group agreement} & Sig. \\
\cmidrule(lr){2-3}\cmidrule(lr){4-4}\cmidrule(lr){5-7}\cmidrule(l){8-8}
Encoder & C own $\blacktriangle$ & $\Delta$C $\blacktriangledown$ & $|\Delta|$ $\blacktriangledown$ &
$\kappa$ $\blacktriangle$ & flip \% $\blacktriangledown$ & noise & /12 $\blacktriangle$ \\
\midrule
\multicolumn{8}{@{}l}{\textit{Reference}} \\
ResNet50 (ImageNet) & 0.568--0.579 & 0.001 & 0.19 & 0.65\,{\tiny[0.61, 0.70]} & 17 & 0.77 & 0/12  \\
\midrule
\multicolumn{8}{@{}l}{\textit{Public pathology FMs}} \\
H-optimus-0 & 0.593--0.630 & 0.005 & 1.31 & 0.17\,{\tiny[0.14, 0.19]} & 42 & 0.51 & 0/12  \\
Virchow2 & 0.602--0.628 & 0.009 & 0.82 & 0.36\,{\tiny[0.32, 0.40]} & 31 & 0.56 & 2/12  \\
CONCH v1.5 (VLM) & 0.623--0.642 & -0.004 & \textbf{0.14} & \textbf{0.80}\,{\tiny[0.78, 0.83]} & \textbf{10} & 0.64 & \textbf{12/12}  \\
KEEP (VLM) & 0.561--0.593 & 0.001 & 1.31 & 0.11\,{\tiny[0.09, 0.13]} & 44 & 0.64 & 0/12  \\
MUSK (VLM) & 0.614--0.637 & 0.006 & 1.29 & 0.18\,{\tiny[0.14, 0.21]} & 41 & 0.60 & 0/12  \\
Phaet$^\dagger$ & 0.625--0.644 & 0.003 & 0.55 & 0.44\,{\tiny[0.39, 0.49]} & 28 & 0.68 & 8/12  \\
Mascaret$^\dagger$ & 0.624--0.652 & -0.001 & 0.17 & 0.78\,{\tiny[0.75, 0.82]} & 11 & 0.69 & \textbf{12/12}  \\
SPECTRA$^\dagger$ & 0.622--0.641 & 0.000 & 0.23 & 0.74\,{\tiny[0.70, 0.77]} & 13 & 0.67 & \textbf{12/12}  \\
\midrule
\multicolumn{8}{@{}l}{\textit{Public pathology FMs and our label-free adaptation}} \\
UNI2-h & 0.594--0.633 & 0.002 & 3.44 & 0.00\,{\tiny[0.00, 0.00]} & 51 & 0.55 & 0/12  \\
\rowcolor{ourshade}
\quad $+$ ours & 0.612--0.638 & 0.007 & 1.10 & 0.21\,{\tiny[0.18, 0.25]} & 40 & 0.53 & 2/12  \\
\addlinespace[2pt]
Phikon-v2 & 0.516--0.595 & 0.005 & 4.26 & 0.00\,{\tiny[0.00, 0.00]} & 49 & 0.67 & 0/12  \\
\rowcolor{ourshade}
\quad $+$ ours & 0.570--0.601 & 0.002 & 2.15 & 0.02\,{\tiny[0.01, 0.03]} & 48 & 0.57 & 0/12  \\
\addlinespace[2pt]
H0-mini & 0.612--0.626 & 0.005 & 0.91 & 0.35\,{\tiny[0.31, 0.39]} & 32 & 0.58 & 3/12  \\
\quad $+$ stain norm. & 0.616--0.630 & 0.002 & 0.57 & 0.47\,{\tiny[0.43, 0.51]} & 26 & 0.57 & 5/12  \\
\rowcolor{ourshade}
\quad $+$ ours & 0.617--0.638 & 0.002 & 0.20 & 0.74\,{\tiny[0.71, 0.78]} & 13 & 0.59 & 10/12  \\
\addlinespace[2pt]
H-optimus-1 & 0.617--0.639 & 0.000 & 0.97 & 0.26\,{\tiny[0.23, 0.30]} & 37 & 0.57 & 2/12  \\
\quad $+$ stain norm. & 0.599--0.630 & -0.005 & 0.87 & 0.29\,{\tiny[0.25, 0.33]} & 35 & 0.53 & 0/12  \\
\rowcolor{ourshade}
\quad $+$ ours & 0.630--0.643 & -0.002 & 0.17 & 0.79\,{\tiny[0.75, 0.81]} & 11 & 0.56 & 11/12  \\
\addlinespace[2pt]
Midnight-12k & 0.610--0.648 & -0.007 & 1.00 & 0.30\,{\tiny[0.25, 0.34]} & 34 & 0.71 & 4/12  \\
\quad $+$ stain norm. & 0.605--0.641 & -0.017 & 1.12 & 0.29\,{\tiny[0.25, 0.33]} & 35 & 0.66 & 1/12  \\
\rowcolor{ourshade}
\quad $+$ ours (Verista) & \textbf{0.630--0.656} & 0.000 & 0.16 & \textbf{0.80}\,{\tiny[0.76, 0.83]} & \textbf{10} & 0.62 & \textbf{12/12}  \\
\bottomrule
\end{tabular}
\end{table}

\subsection{An outcome-free screen flags unstable encoders before survival training}
\begin{figure}[!t]
\centering
\includegraphics[width=0.8\textwidth]{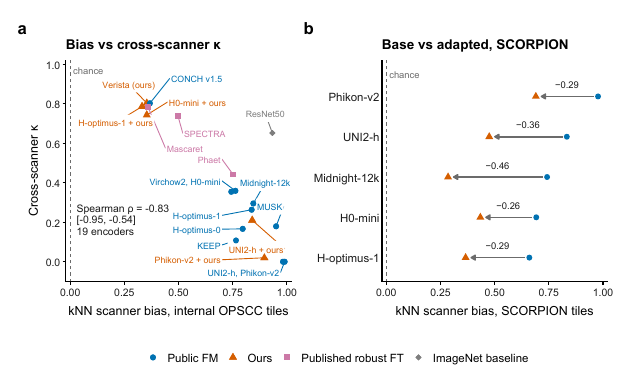}
\caption{Outcome-free screen. (a)~kNN scanner bias on internal-cohort tiles against cross-scanner $\kappa$ (ABMIL, median over 12 settings) for 19 encoders (one dot per encoder; colour: public FM, adapted (ours), published robustness fine-tune, ImageNet baseline; bias 0 is chance). Spearman $\rho$ with 95\% encoder-bootstrap CI. (b)~The same bias on the independent SCORPION benchmark for each encoder before (dot) and after (arrow) the adaptation; numbers give the change.}
\label{fig:screen}
\end{figure}

kNN scanner bias, computed from tiles without outcomes, flagged the encoders whose risk groups would be unstable before any survival
model was trained. Across 19 encoders (the 13 public FMs of Table~\ref{tab:ccf}, our five adapted encoders and the ImageNet ResNet50),
bias correlated with ABMIL $\kappa$ at $\rho=-0.83$ (95\% CI $-0.95$ to $-0.54$; leave-one-encoder-out $-0.90$ to $-0.80$;
Fig.~\ref{fig:screen}a), the highest point estimate among the measures compared, as for mean pooling ($\rho=-0.80$) and
comparable to the best for PANTHER ($-0.61$, against $-0.63$ to $-0.66$ for drift, offset and retrieval; Table~\ref{tab:screen},
Fig.~\ref{fig:screen_aggs}). Unlike the offset and retrieval measures, it does not by construction require the same patients on each
scanner, although here it was computed on same-glass scans. Scanner decodability alone does not suffice: linear probes decode the
scanner from every encoder (tile accuracy $\geq0.95$) but rank encoders less well ($\rho=-0.60$ from tiles, $-0.45$ from slide means).

The screen separates stable from unstable encoders rather than ranking them finely. Thirteen of the 19 encoders had $\kappa$ below
their training-noise reference. The six that did not (SPECTRA, CONCH v1.5, Mascaret, Verista and our adapted H-optimus-1 and H0-mini)
had the lowest bias (0.33--0.50, against 0.74 for the next encoder). Within these six, $\kappa$ spans only 0.74--0.80 and does not
follow bias ($\rho=-0.26$); within the other 13, the association is weaker ($\rho=-0.55$, 95\% CI $-0.91$ to $0.08$). The overall
association survives three checks: the 13 public FMs alone give $\rho=-0.88$ ($-0.98$ to $-0.56$); resampling base-model families
instead of encoders gives a similar interval ($-0.95$ to $-0.49$); and bias on the internal tiles also correlates with agreement on the
external cohort ($\rho=-0.71$, $-0.92$ to $-0.20$; all 13 externally scored encoders, ensemble $\kappa$). The screen is a candidate
triage measure in this setting: no portable cutoff has been validated, and it does not replace testing agreement on paired scans.

\subsection{Label-free adaptation restores agreement on three of five encoders}
\label{sec:adapt_results}
Adaptation made the risk groups of Midnight-12k, H-optimus-1 and H0-mini stable across scanners, with small changes in discrimination.
It raised $\kappa$ from 0.30 to 0.80, from 0.26 to 0.79 and from 0.35 to 0.74 (Table~\ref{tab:ccf}), cut the risk shift to 0.16, 0.17 and 0.20 SD, and raised the number of settings with significant risk-group
separation from 4, 2 and 3 to 12, 11 and 10 of 12 (descriptive counts). Own-scanner discrimination was preserved (C-index
0.630--0.656 after vs 0.610--0.648 before adaptation for Midnight-12k). The gain does not depend on a lucky run: across three
fine-tuning seeds, $\kappa$ varied by at most 0.02 for every encoder (Table~\ref{tab:seeds}), and over the five CV repeats, each a
retraining on a new patient split, $\kappa$ ranged from 0.77 to 0.80 for Verista against 0.18 to 0.40 for Midnight-12k (H-optimus-1:
0.75--0.81 vs 0.19--0.38; H0-mini: 0.73--0.76 vs 0.29--0.46). A small upward offset remains: 85--87\% of the remaining risk-group
changes went from low to high risk, against 97--99\% before adaptation (median over the 12 settings), as for the published fine-tunes
and CONCH v1.5 (75--94\%).

Verista matched the published fine-tunes of the same encoder internally but agreed less well externally. Internally, its risk
groups agreed as well as those of Mascaret, the label-free fine-tune ($\kappa$ 0.80 vs 0.78; paired difference $+0.02$, 95\% CI
$-0.01$ to $+0.05$), and better than those of SPECTRA, which was trained on paired scans (0.74; $+0.07$, 0.03 to 0.09;
Table~\ref{tab:paired}). Externally, its five-model ensemble agreed less well than those of SPECTRA (0.83 vs 0.90; $-0.07$, $-0.16$
to $-0.004$) and Mascaret (0.92; $-0.08$, $-0.17$ to $-0.02$; Table~\ref{tab:ext}).

Where adaptation failed, the internal tiles showed it in advance. It helped UNI2-h only partly ($\kappa$ 0.00 $\rightarrow$ 0.21) and
did not help Phikon-v2 (0.00 $\rightarrow$ 0.02), and for both the kNN bias on the internal tiles hardly moved (0.99 $\rightarrow$
0.84 and 0.98 $\rightarrow$ 0.90). A benchmark on other tissue is a weaker guide: on SCORPION (Fig.~\ref{fig:screen}b), adaptation
lowered the bias of all five encoders by 0.26--0.46, although Phikon-v2 remained the most biased (0.977 $\rightarrow$ 0.690).

\begin{figure}[!t]
\centering
\includegraphics[width=\textwidth]{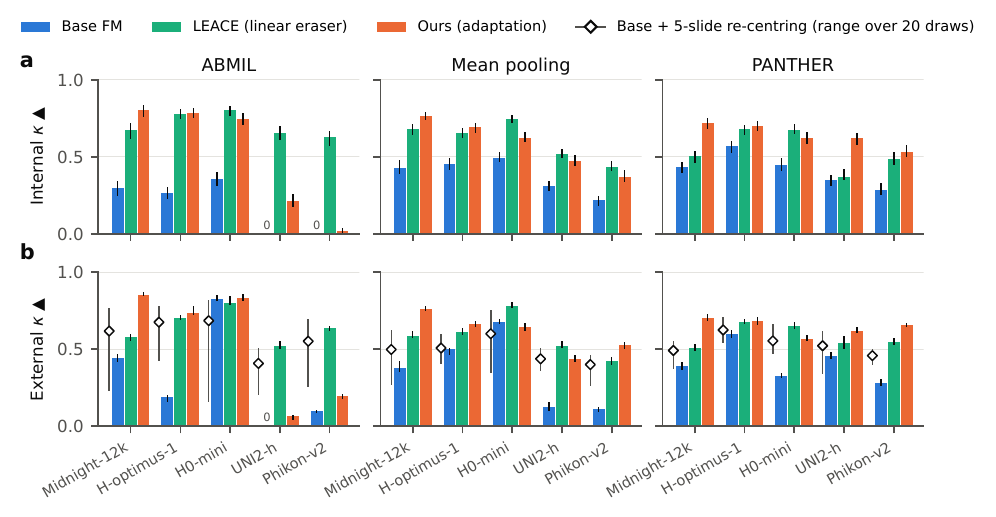}
\caption{Two outcome-free routes to stable risk groups, per encoder and aggregator: the eraser (LEACE~\cite{belrose2023leace}; Sec.~\ref{sec:leace}) and the adaptation, against the base encoder. \textbf{a:} internal cross-scanner $\kappa$, median over 12 settings with 95\% CI; the eraser is fitted on all three internal scanners, cross-fitted over patients (transductive, Sec.~\ref{sec:leace}). \textbf{b:} external fold-model $\kappa$ between a patient's Philips and Ventana risk groups (5-year DFS; Sec.~\ref{sec:extval}), median over 20 draws of 5 slides per external scanner, left out of every arm; whiskers: range over draws. Hollow diamond: base encoder with each external scanner's features re-centred on the 5 drawn slides; line: range over draws. ``0'': $\kappa=0.00$. Discrimination: Fig.~\ref{fig:routes_dc}.}
\label{fig:agg_gain}
\end{figure}

\paragraph{The gain holds across aggregators, with small changes in discrimination.}
After adaptation, $\kappa$ was higher in all 15 encoder--aggregator combinations, with non-overlapping 95\% CIs
(Fig.~\ref{fig:agg_gain}a). The gain was largest with ABMIL ($+0.39$ to
$+0.52$ for Midnight-12k, H-optimus-1 and H0-mini), whose base models agreed least, and smaller with mean pooling and PANTHER ($+0.13$
to $+0.34$ for the same encoders, whose base models already agreed more, $\kappa$ 0.43--0.57; $+0.15$ to $+0.27$ for UNI2-h and
Phikon-v2). The median paired change in C-index on the new scanner was between $-0.004$ and $+0.024$ in all 15 combinations. Stable
risk groups do not guarantee separation: with mean pooling, the adapted H-optimus-1, H0-mini, UNI2-h and Phikon-v2 separated the risk
groups in at most 2 of 12 settings, against 12 for Verista (Table~\ref{tab:aggregators}). Nor is stability specific to FMs: with
PANTHER, the ImageNet ResNet50 agreed as well as the adapted encoders ($\kappa=0.74$; 12 of 12 settings separated; C-index 0.63).

\paragraph{Per-slide stain normalisation is not a substitute.}
Macenko normalisation with one stain estimate per slide, applied before the unchanged encoder (``$+$ stain norm.'' rows of
Table~\ref{tab:ccf}), raised ABMIL $\kappa$ only for H0-mini (0.35 $\rightarrow$ 0.47; significant separation in 5 of 12 settings).
It did not raise $\kappa$ for H-optimus-1 (0.26 $\rightarrow$ 0.29) or Midnight-12k (0.30 $\rightarrow$ 0.29), against 0.74, 0.79 and
0.80 after adaptation. Adaptation was better in all nine encoder--aggregator combinations.

\paragraph{Linear concept erasure does not lower scanner bias on unseen scanners.}
The eraser (LEACE, Sec.~\ref{sec:leace}) raised agreement on the scanners it was fitted on, including where the adaptation failed,
but did not lower scanner bias on a scanner left out of its fit. Fitted on all three internal scanners, it raised internal $\kappa$ for
every encoder and aggregator; under ABMIL, it raised $\kappa$ for UNI2-h and Phikon-v2 from 0.00 to 0.65 and 0.63 (externally 0.52 and
0.64; Fig.~\ref{fig:agg_gain}a,b). The median paired C-index change was $-0.007$ to $+0.016$. Refitted without one scanner, it left
that scanner's kNN bias within 0.06 of the uncorrected value for all five base encoders. Adaptation, by contrast, lowered held-out-scanner
bias for Midnight-12k, H-optimus-1 and H0-mini (0.67--0.94 $\rightarrow$ 0.22--0.53), but not for UNI2-h and Phikon-v2 (0.81--0.91),
the two encoders it did not rescue. A linear probe does not separate the two routes: it detected a held-out scanner with AUC 0.99--1.00
for every base and adapted encoder (Sec.~\ref{app:leace}). On the external cohort, both scanner vendors are in the eraser's fit. There,
the median fold-model $\kappa$ over the five encoders was higher with the adaptation than with the eraser under every aggregator (ABMIL 0.74 vs 0.64,
base 0.19; mean pooling 0.64 vs 0.59; PANTHER 0.66 vs 0.55; Table~\ref{tab:leace}). With either route, the median external C-index stayed
within 0.006 of the base encoders (Fig.~\ref{fig:routes_dc}).

\paragraph{Test-time fixes require slides from every new scanner.}
Re-centring each external scanner's features on the training mean, or setting the cutoff to that scanner's median score, keeps the
base encoder but requires a batch of unlabelled slides from every new scanner. With all 243 slides per external scanner, both fixes
raised fold-model $\kappa$ for Midnight-12k (0.44 $\rightarrow$ 0.74 and 0.75; Verista 0.86) and H-optimus-1 (0.19 $\rightarrow$ 0.70 and 0.72;
adapted 0.74). For H0-mini, both reached 0.87, slightly above the adaptation (0.83). For UNI2-h and Phikon-v2, where the adaptation
failed, they reached 0.49--0.69 (Table~\ref{tab:align}). With five slides per scanner, the result
depended strongly on which slides were drawn (Fig.~\ref{fig:agg_gain}b). Both fixes also make the new site resemble the training
cohort: re-centring lowered the share of external patients that base Midnight-12k called high risk from 84\% to 40\%, removing
differences in case mix together with the scanner offset.

\subsection{External validation and abstention}
\begin{figure}[!t]
\centering
\includegraphics[width=\textwidth]{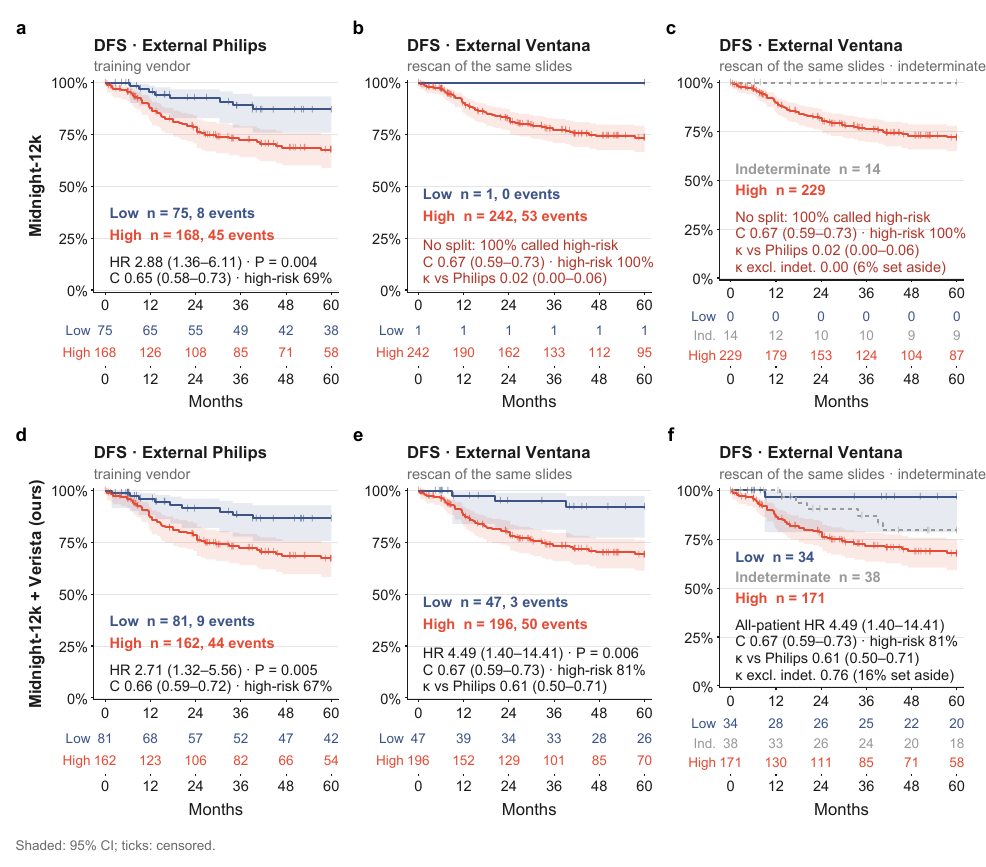}
\caption{External validation, 5-year DFS ($n=243$; each glass slide scanned on Philips and Ventana). Risk groups: majority vote of five ABMIL fold models trained on the internal Philips scans and applied unchanged. Top: base Midnight-12k (a--c); bottom: Verista (d--f). Columns: external Philips scan; Ventana scan of the same glass; the same Ventana scan with patients within 0.25 SD of the cutoff set aside as indeterminate (grey, dashed). Training on Philips gives the lowest agreement for both models: Verista's ensemble $\kappa$ is 0.61 here (Table~\ref{tab:ext}: 0.83, median over training scanners) and 0.76 with the indeterminate patients (16\%) set aside (f; its hazard ratio is that of all patients, as in e); the base model's stays near 0, as it calls 242 of 243 patients high risk on the Ventana scan (b, c).}
\label{fig:ext}
\end{figure}

At a second institution, Verista's risk groups were far more stable across scanners than those of the base model and still separated
survival, without retraining or re-thresholding (5-year DFS; Table~\ref{tab:ext}, every setting in Table~\ref{tab:ext_settings}).
For the five-model ensemble that assigns the risk groups, agreement between a patient's Philips and Ventana risk groups rose from
$\kappa=0.41$ to 0.83 (median over the three training scanners, 95\% CI 0.75 to 0.88; paired gain $+0.43$, 0.31 to 0.52). The gain held
for every training scanner, but agreement was lowest for models trained on Philips (0.61, 0.50 to 0.71; base 0.02), against 0.84 and
0.83 for Hamamatsu and Ventana. The individual fold models agreed slightly more (median 0.86 vs 0.44; Sec.~\ref{sec:extval}). The
ensemble's risk groups separated significantly (unadjusted log-rank, FDR-corrected) in all six settings (3 internal training scanners
$\times$ 2 external scanners; base 4 of 6), with a similar C-index (median 0.66 vs 0.67). Adjusted for stage, age and sex (166
complete cases), the risk group remained associated with DFS (median hazard ratio 2.28), significantly in 2 of 6 settings (with smoking
and with imputed covariates: Tables~\ref{tab:miss} and~\ref{tab:mi}). Survival curves are shown in Fig.~\ref{fig:ext} and, for further
encoders, in Fig.~\ref{fig:km_unc}.

Part of the excess of high-risk calls at the new site comes from the site, not the scanner. Trained on Philips, both models
already called two-thirds of patients high risk on the external Philips scan (Verista 67\%, base 69\%); on the Ventana scan of the same
glass, Verista called 81\% and the base model 242 of 243 patients (Fig.~\ref{fig:ext}a,b,d,e). Over the six settings, Verista called a
median of 69\% of external patients high risk (base 84\%).

Stability alone is not enough. The CONCH v1.5 model's risk groups agreed across the external scanners ($\kappa=0.83$) but separated in
none of the six settings after FDR correction (median adjusted hazard ratio 1.48).

\begin{table}[!t]
\centering
\caption{External cohort (5-year DFS, ABMIL); models and cutoff unchanged from the internal cohort. All columns describe the
five-model majority-vote ensemble that assigns the risk groups. $\kappa$: agreement of a patient's Philips and Ventana risk groups,
median over the 3 training scanners (range; per-scanner 95\% CIs in Table~\ref{tab:ext_settings}). High\%, Sig.\ and
HR$_{\text{adj}}$: median over the 6 settings (3 training $\times$ 2 external scanners). High\%: patients called high
risk; Sig.: FDR-significant log-rank separation; HR$_{\text{adj}}$: Cox HR of the risk group adjusted for stage, age and sex, median
(range), complete cases ($n=166$; base Midnight-12k estimable in 4 of 6 settings, Table~\ref{tab:mi}). $^\dagger$Published robustness
fine-tunes of Midnight-12k.}
\label{tab:ext}
\scriptsize
\setlength{\tabcolsep}{2pt}
\begin{tabular}{@{}lcccc@{}}
\toprule
Encoder & $\kappa$ $\blacktriangle$ & High\% & Sig. $\blacktriangle$ & HR$_{\text{adj}}$ \\
\midrule
Midnight-12k & 0.41 (0.02--0.51) & 84 & 4/6 & 2.35 (1.66--4.77) \\
\rowcolor{ourshade}\quad $+$ ours (Verista) & 0.83 (0.61--0.84) & 69 & 6/6 & 2.28 (1.50--3.90) \\
\midrule
SPECTRA$^\dagger$ & 0.90 (0.68--0.93) & 66 & 6/6 & 2.16 (1.70--2.98) \\
Mascaret$^\dagger$ & 0.92 (0.62--0.94) & 68 & 5/6 & 2.10 (1.25--2.70) \\
\midrule
CONCH v1.5 (VLM) & 0.83 (0.68--0.86) & 76 & 0/6 & 1.48 (1.09--1.97) \\
\bottomrule
\end{tabular}
\end{table}

An indeterminate band around the cutoff catches most of the remaining changes, at the cost of abstaining for about a quarter of
patients. For Verista, a band of $\pm0.25$ SD on the scan in hand flagged 25\% of internal and 22\% of external patients (external:
median over the 6 settings of training scanner and scan in hand). Internally it contained about two-thirds of the risk-group changes (flip rate 12.6\% overall,
5.7\% among the remaining patients; Table~\ref{tab:band}); externally, for the five-model ensemble, it set aside a median of 71\% of
the Philips--Ventana changes (42--83\% over the 6 settings; flip rate 7.4\% overall, 2.6\% among the remaining patients;
Fig.~\ref{fig:ext}). The patients set aside had intermediate outcomes: within the DFS settings, 29\% of them had an event internally
and 17\% externally, between the low (18\%, 9\%) and high groups (42\%, 28\%), with median hazard ratios against the low group of 1.8
and 2.2 (high: 2.7 and 3.4), although the per-setting intervals for the indeterminate group mostly include 1.

	\section{Discussion and Limitations}
Rescanning the same glass can change a patient's survival risk group without changing the C-index. A uniform score shift preserves the ranking but moves patients across a fixed cutoff, and for some widely used encoders it reduced cross-scanner agreement to chance. The failure can be flagged in advance: in our encoders, an outcome-free tile-level scanner bias separated stable from unstable encoders before survival training. It is reducible without outcomes or scanner labels: a low-rank adaptation on public TCGA slides restored agreement for three of five encoders and, for Midnight-12k, transferred to a second institution without re-thresholding. An exploratory indeterminate band around the cutoff set aside most of the remaining risk-group changes, at the cost of abstaining for about a quarter of patients. Scanner erasure and test-time re-centring also raise agreement, but they need scanner-labelled data or slides from every new scanner. For a thresholded survival model, we therefore recommend reporting cross-scanner agreement on paired scans alongside the C-index. Before that test, kNN scanner bias can triage encoders and adaptation can raise agreement where the bias is high; an indeterminate band is a candidate safeguard that still needs validation within a specific clinical workflow.

\paragraph{Why do some encoders fail and others hold?}
UNI2-h and Phikon-v2 carry the most scanner signal. Their adaptation met its training objective but did not carry over to real rescans. It reduced the drift under simulated scanner change by 88\% and 85\%, as much as for Midnight-12k and H-optimus-1 (92\% and 91\%), but their kNN bias fell by only 15\% and 9\%, against 58\% and 60\% (Table~\ref{tab:why}; percentages from unrounded values). We recomputed the kNN bias on a 60-patient sample after filtering the tiles before encoding: removing colour (greyscale) removed 52\% and 45\% of their remaining bias, whereas removing fine texture (a $2\times$ downsample--upsample) removed 30\% and 1\%. Neither filter substantially changed the far smaller remaining bias of the other two encoders. The scanner signal left in UNI2-h and Phikon-v2 is therefore largely colour that the simulated colour changes did not teach these two encoders to ignore, although the same simulation sufficed for Midnight-12k and H-optimus-1. This residual still affects risk groups: encoders with a median shift of 0.8--1.1~SD had $\kappa$ of only 0.21--0.36 (Table~\ref{tab:ccf}), and the adapted UNI2-h (1.1~SD) is among them.

CONCH v1.5 is the opposite case. Without adaptation, it had the smallest risk shift of all encoders (0.14~SD) and agreed as well as our best adapted encoder. The vision--language objective alone does not explain this: KEEP and MUSK had high kNN bias (0.77 and 0.95) and low agreement ($\kappa=0.11$ and $0.18$). Candidate explanations are its pretraining data, its caption-based objective and its larger field of view (256\,$\mu$m tiles against 112\,$\mu$m for the other encoders). Stable agreement does not imply prognostic transfer: externally, the risk groups of CONCH v1.5 agreed across scanners but separated in none of the six settings. The ImageNet ResNet50, the clearest exception to the screen, shows the same internally. With ABMIL, its risk groups were largely stable despite high kNN bias (0.93; $\kappa=0.65$), but its scores were barely prognostic (C-index 0.568--0.579; 0/12 settings separated; Table~\ref{tab:ccf}). Agreement must therefore be read together with discrimination. Discrimination is itself modest here (internal C-index 0.52--0.66 across encoders), so a stable risk group is necessary but not sufficient for a clinically useful one.

\paragraph{Why does the aggregator matter?}
A rescan shifts the features of every tile in roughly the same direction. To test whether this common offset causes the score shift, we
added only the offset to the tiles of the training scanner and compared the resulting score change with that of the real rescan, using
random shifts of the same size as a control (Sec.~\ref{app:offset}). With ABMIL, the real rescan shifted risk scores by
$+1.02$ to $+4.57$~SD. Adding only the offset reproduced 77--100\% of this shift, whereas random shifts of the same size moved scores by
at most 0.39~SD. The ABMIL score therefore responds specifically to the direction in which scanners differ. With mean pooling, the real
rescan and the offset both moved scores by at most 0.16~SD for four of the five encoders (Phikon-v2 $+0.64$), a small fraction of the
ABMIL shift: the weights of the mean-pooling head are nearly orthogonal to the scanner offset. The aggregation pipeline therefore determines how much of the scanner offset reaches the score; this offset is also what
re-centring and the eraser remove. Adaptation raised agreement under every aggregator.

With five unlabelled slides per new scanner, test-time re-centring matched or beat the adaptation only for UNI2-h and Phikon-v2, where the adaptation failed (3 of 15 external encoder--aggregator combinations); its agreement depended strongly on which slides were drawn (Table~\ref{tab:leace}), and it needs slides from the new site and assumes an unchanged case mix. The eraser needs no slides from the new site. In both cohorts, it agreed better than the adaptation for UNI2-h and Phikon-v2 under ABMIL and in three further combinations, UNI2-h under mean pooling and H0-mini under mean pooling and PANTHER (Fig.~\ref{fig:agg_gain}a,b), but it requires scanner-labelled multi-scanner data and did not lower the kNN bias of a scanner left out of its fit. Where such data exist, the eraser is the fallback for encoders the adaptation cannot rescue.

The study has limits. It covers one disease, HPV-associated oropharyngeal cancer, defined as HPV-positive in the internal cohort and p16-positive in the external cohort; HPV-negative disease is untested. It spans two institutions and three scanner models, and the external scanners come from the same two vendors as two of the internal ones. The adaptation helped UNI2-h only partly and Phikon-v2 not at all, and the encoder properties that predict its success are unidentified; the vision--language encoders were not adapted. The screen rests on 19 encoders that share base models and was computed on same-glass scans.

	\section*{Ethics statement}
	This retrospective study was approved by the institutional review boards of Cleveland Clinic and Vanderbilt University Medical Center, which waived the requirement for informed consent.
	
	\section*{Code availability}
	Code for the adaptation, the survival benchmark and the agreement analyses is available at \url{https://github.com/sandman002/SGDR}.
	
	\bibliographystyle{unsrtnat}
	\bibliography{refs}
	
	\clearpage
	\appendix
	\renewcommand{\thesection}{S\arabic{section}}\renewcommand{\theHsection}{S\arabic{section}}
	\setcounter{table}{0}\renewcommand{\thetable}{S\arabic{table}}\renewcommand{\theHtable}{S\arabic{table}}
	\setcounter{figure}{0}\renewcommand{\thefigure}{S\arabic{figure}}\renewcommand{\theHfigure}{S\arabic{figure}}
	\setcounter{equation}{0}\renewcommand{\theequation}{S\arabic{equation}}\renewcommand{\theHequation}{S\arabic{equation}}

	\begin{center}
		\hrule height 1.2pt
		\vspace{10pt}
		{\LARGE\bfseries Supplementary Material\par}
		\vspace{10pt}
		\hrule height 0.6pt
	\end{center}
	
	\vspace{10pt}
	
	\section{Implementation details}
\label{app:adapt}
\paragraph{Estimating a slide's stain (Macenko).}
\begin{enumerate}
\item Convert pixels to optical density, $\text{OD}=-\ln\big((\text{RGB}+1)/256\big)$, and keep the pixels with OD above 0.15 in every channel (at most 200,000 pixels are used).
\item Project them onto the plane of the two leading eigenvectors of their OD covariance. The 1st and 99th percentile directions are the two stain vectors; H is the one with the larger red OD.
\item Fit each pixel's amounts of H and E by least squares. The 99th percentile of these amounts is the slide's maximum H and E concentration.
\item If the estimate is implausible (H and E less than $8^\circ$ apart, negative vector components, or a maximum concentration outside $[0.2,6.0]$), the reference stain is used instead.
\end{enumerate}
For the test-time baseline, the stain is estimated from 16 tiles spread evenly over the slide, and all of its tiles are normalised before the frozen encoder. For the adaptation, the stain of each training slide is
estimated from its sampled tiles (up to 200 tiles of 256 px).
\paragraph{Normalising a tile.}
The tile is split into H and E amounts (by least squares with the slide's stain) and a residual (blood, pigment). The amounts are multiplied by the ratio of the reference to the slide's maximum concentration
(bounded to $[0.5,2]$), and the tile is redrawn with the reference vectors plus the unchanged residual. The reference is that of Macenko et al.: H $=(0.563,0.720,0.406)$, E $=(0.216,0.801,0.558)$, maximum
concentrations $(1.97,1.03)$.
\paragraph{Stain bank and augmentation.}
The bank holds one stain per training slide: 636 slides (TCGA bladder urothelial carcinoma, BLCA, 152; cutaneous melanoma, SKCM, 126; thyroid carcinoma, THCA, 125; cervical squamous cell
carcinoma and endocervical adenocarcinoma, CESC, 119; sarcoma, SARC, 63; uterine corpus endometrial carcinoma, UCEC, 51) from 142 tissue-source sites; none was rejected. Tiles for the estimate are 256 px at
0.5\,$\mu$m/px from tissue regions (tissue fraction at least 0.6), after rejecting mostly-glass or low-detail tiles and tiles with an IHC-like brown fraction above 0.2. In an augmented view, with probability
0.5 the tile's stain is replaced by a bank stain (amounts rescaled as above); otherwise its own stain vectors are rotated by up to $\pm6^\circ$. Amounts are then scaled by a factor in $[0.75,1.25]$ and shifted
by up to $\pm0.05$, and with probability 0.15 a view is left unchanged.
\paragraph{Scanner simulation.}
After the stain step, with probability 0.8 the RGB values are multiplied by a colour matrix $I+E$ with entries of $E$ drawn from $\mathcal{N}(0,0.03^2)$,
followed with probability 0.5 by a white-balance correction (division by the transformed white point, clipped to $[0.5,2]$). Each channel then gets a gamma
$\exp(g)$, $g\sim\mathcal{N}(0,0.08^2)$. With probability 0.25 the tile is blurred (Gaussian, $\sigma\in[0.3,1.2]$ px), or else with probability 0.25 sharpened
(unsharp mask, amount $\in[0.3,1.0]$); with probability 0.3 Gaussian noise (SD $\in[0,0.02]$) is added, and with probability 0.5 the tile is JPEG-compressed
(quality 50--95).
\paragraph{Training.}
LoRA is applied to the qkv and projection layers of every attention block and to the fc1 and fc2 layers of every MLP, with weight decay 0.05, 300 warm-up steps, gradient clipping 1.0 and bf16. The three random seeds are 1337, 1338 and 1339. All encoders share this configuration, without per-encoder tuning, and every run uses the final checkpoint (step 4,000), a rule
fixed before the survival analyses; the periodic validation only monitors training and is not used to select a checkpoint.
\paragraph{Aggregators: mean pooling and PANTHER.}
Mean pooling averages a slide's tile features. PANTHER follows the official survival configuration: 16 prototypes from $k$-means on training
tiles, one MAP-EM step of a diagonal Gaussian mixture per slide initialised at the prototypes ($\tau=1$), and the slide vector
$[\pi,\mu,\Sigma]$ of dimension $16(1+2d)$ for $d$-dimensional tile features. Prototypes are refitted for every repeat, fold and training scanner from that fold's training
patients only. Both are followed by a linear Cox head without bias, trained with the Breslow partial likelihood (risk sets formed within each shuffled minibatch), AdamW (learning rate
$10^{-4}$, weight decay $10^{-5}$), a cosine schedule, batch size 64 and 50 epochs; as for ABMIL, the epoch with the best validation C-index
on the training scanner is kept. Two deviations from the official setup reduce cost: prototypes are fitted on 200,000 training tiles
(official 1.6 million) with GPU $k$-means (3 restarts, $k$-means++ initialisation), and the epoch is selected on validation instead of
taking the last one. Folds, cutoff rule and saved quantities are as for ABMIL.
\paragraph{Ablation of the stain-normalised target.}
To isolate the Macenko-normalised target, we repeated the adaptation with the un-normalised tile as the teacher's input, everything else
unchanged, and compared the embeddings on SCORPION~\cite{ryu2025scorpion}, a benchmark of 480 tissue samples each scanned on five scanners
(Table~\ref{tab:clean}). Most of the reduction in scanner bias comes from the adaptation itself: without the normalised target, kNN bias
still fell from 0.66--0.98 to 0.31--0.72. The normalised target lowered it further in all five encoders, by 0.01--0.03 (5--11\% of the
total reduction), and improved mixed-scanner top-1 retrieval in four of five, most for Midnight-12k (0.557 $\rightarrow$ 0.714) and
Phikon-v2 (0.629 $\rightarrow$ 0.693). This comparison uses one training seed and embedding metrics only; we did not test whether the
difference carries through to survival agreement.

\paragraph{Agreement and confidence intervals.}
\label{app:stats}
Bootstrap intervals use 2,000--10,000 patient-level resamples. Within an internal setting, $\kappa$ is computed over the calls of all five
cross-validation repeats, so each held-out patient contributes once per repeat. The bootstrap keeps the fold models fixed; the variation from
retraining the survival model is given by the training-noise $\kappa$. Because that reference compares two models on one scan, whereas the
cross-scanner $\kappa$ compares one model on two scans, a stable encoder can exceed it (Verista: 0.80 against 0.62). The settings share
patients and models, so the number of significant settings is a descriptive count rather than a set of independent tests; we do not correct
across encoders or aggregators. For paired comparisons of two encoders' survival models, $\kappa$ is computed for both on each resample and
the 95\% interval of the difference is reported. Embedding drift is averaged over 1,600 Ventana tiles of 50 internal patients (two draws per
slide, shared by its tiles); the change is drawn from the augmentation used for adaptation (Sec.~\ref{sec:adapt}): stain and scanner
simulation for the screen, and the scanner simulation alone in Table~\ref{tab:why}.

\paragraph{Scanner offset and the ABMIL score shift.}
\label{app:offset}
For each internal fold model of the external analysis (repeat 0, DFS, 3 training scanners $\times$ 5 folds) and its held-out patients, we
scored the training-scanner slide unchanged, the same patient's slide on each other internal scanner, and the training-scanner tiles shifted by
the mean offset $D$ between the two scanners (difference of the mean per-slide means over the held-out patients), by $-D$, and by eight random
directions of the same length (four isotropic, four drawn from the tile covariance, each with both signs). The score change is expressed in
training-score standard deviations, as the median over patients and then over models. With ABMIL, the real rescan shifted scores by $+1.02$
to $+4.57$ (Midnight-12k 1.10, H-optimus-1 1.37, H0-mini 1.02, UNI2-h 4.57, Phikon-v2 4.46); the offset $D$ alone gave $+0.79$ to $+4.20$
(77--100\% of the real shift), $-D$ gave $-0.66$ to $-2.87$, and random directions gave at most $0.39$ in absolute value. With mean pooling,
the offset $D$ shifted scores by $-0.15$ to $+0.07$ and the real rescan by $-0.16$ to $+0.11$ for four of the five encoders (Phikon-v2 $+0.64$ for
both). The ABMIL shift therefore follows the direction of the scanner offset, whereas the linear head of mean pooling, whose score change
is the product of its weights and $D$, has weights nearly orthogonal to it.

\paragraph{Linear concept erasure with LEACE.}
\label{app:leace}
The eraser (Sec.~\ref{sec:leace}) is computed in float64 from the 64 cached tiles per scan of each internal patient and scanner, with the
scanner as a three-class label; eigenvalues of the feature covariance below $10^{-6}$ of the largest are dropped before whitening. Internally,
the patients are split into two seeded halves and each patient's tiles are erased with the eraser fitted on the other half, so no patient's own
tiles enter its eraser; the survival benchmark is then rerun unchanged on the erased features (all repeats, folds, endpoints and training
scanners; all three aggregators). For the external cohort, one eraser is fitted on all internal patients and frozen, and the survival models (repeat 0, five folds per training scanner, as for the other external models) are retrained on erased internal
features. To test an unseen scanner, we refitted the eraser on two of the three internal scanners (two classes, rank 1) and measured, on the
held-out scanner, the kNN scanner bias of its tiles and a patient-grouped linear probe of that scanner against the other two (cross-fitted
over patients as above). For the five base encoders, the probe AUC on the held-out scanner was 0.999--1.000 (uncorrected 0.999--1.000; eraser
fitted on all three scanners 0.46--0.51), and its kNN bias was 0.62--1.00 (uncorrected 0.67--1.00; all three scanners 0.26--0.97).
Without erasure, the five adapted encoders gave probe AUC 0.987--1.000 on the held-out scanner and kNN bias 0.22--0.53 (Midnight-12k,
H-optimus-1, H0-mini) and 0.81--0.91 (UNI2-h, Phikon-v2).
External agreement for every combination of eraser, 5-slide re-centring and adaptation is in Table~\ref{tab:leace}; adding re-centring to the
eraser lowered $\kappa$ in 13 of 15 combinations (by up to 0.21) and raised it in none by more than 0.01.

\paragraph{Hardware and software.}
Adaptation runs were trained on a single NVIDIA GeForce RTX 4090 (24\,GB) under Windows~11 with Python 3.12, PyTorch 2.11 (CUDA 12.8), timm 1.0.30 and
PEFT 0.21.2. A 4,000-step run, including periodic validation, took 0.5\,h for H0-mini, 1.1\,h for Phikon-v2, 2.4\,h for UNI2-h, 3.9\,h for H-optimus-1 and
4.3\,h for Midnight-12k. Tile features were extracted with TRIDENT~\cite{zhang2025standardizing}.

\section{Supplementary tables}
\label{app:tables}
\begin{table}[!t]
\centering
\caption{Patient and cohort characteristics (aggregated; no patient-level data). Internal: oropharyngeal carcinoma, HPV-positive, one H\&E slide
per patient scanned on three scanners; external: p16-positive oropharyngeal carcinoma from a second institution, scanned on two scanners.
Stage: AJCC 8th edition. $^{a}$Known for 210 of 243 patients. $^{b}$Known for 242. $^{c}$Known for 166. $^{d}$Reverse Kaplan--Meier, overall-survival time.
$^{e}$One minus the Kaplan--Meier estimate at 60 months (external: follow-up censored at 5 years). $^{f}$Known for 209; former and current smokers counted as ever.}
\label{tab:cohort}
\scriptsize
\setlength{\tabcolsep}{5pt}
\begin{tabular}{@{}lcc@{}}
\toprule
 & Internal cohort & External cohort \\
\midrule
Scanners (same glass) & Ventana, Philips, Hamamatsu & Philips, Ventana \\
Patients analysed & 303 (of 309 extracted) & 243 \\
Age, years, median (IQR) & 58 (53--64) & 58 (51--65)$^{a}$ \\
Male & 262 (86\%) & 221 (91\%)$^{b}$ \\
Stage I & 141 (47\%) & 105 (63\%)$^{c}$ \\
Stage II / III / IV & 82 (27\%) / 79 (26\%) / 1 (0\%) & 43 (26\%) / 17 (10\%) / 1 (1\%) \\
HPV-positive & 303 (100\%) & -- \\
p16-positive & -- & 243 (100\%) \\
Never smoker / ever smoker & 108 (36\%) / 195 (64\%) & 97 (46\%) / 112 (54\%)$^{f}$ \\
Base of tongue / tonsil / other & 175 (58\%) / 119 (39\%) / 9 (3\%) & -- \\
Year of diagnosis & -- & 2003--2017 \\
DFS events / OS events & 95 / 75 & 62 / 50 \\
Median follow-up, months$^{d}$ & 80 & 62 \\
5-year DFS event probability$^{e}$ & 26\% & 26\% \\
\bottomrule
\end{tabular}
\end{table}

\begin{table}[!tbp]
\centering
\caption{Outcome-free measures of scanner sensitivity as predictors of cross-scanner agreement: Spearman $\rho$ between each
measure and the survival model's $\kappa$ across 19 encoders, per aggregator (ABMIL with 95\% encoder-bootstrap CI). Negative $\rho$: more
scanner-sensitive encoders agree less ($\blacktriangledown$: more negative is better). Bold: strongest per aggregator.}
\label{tab:screen}
\scriptsize
\setlength{\tabcolsep}{3.5pt}
\renewcommand{\arraystretch}{1.1}
\begin{tabular}{@{}p{3.9cm}p{2.4cm}p{1.9cm}cc@{}}
\toprule
\raggedright Measure & \raggedright Requires & \centering $\rho$ ABMIL $\blacktriangledown$ & $\rho$ mean $\blacktriangledown$ & $\rho$ PANTHER $\blacktriangledown$ \tabularnewline
\midrule
\raggedright kNN scanner bias (ours) & \raggedright scanner-labelled tiles & \centering $\mathbf{-0.83}$\newline {\tiny[$-0.95$, $-0.54$]} & $\mathbf{-0.80}$ & $-0.61$ \tabularnewline\addlinespace[3pt]
\raggedright Embedding drift under simulated scanner/stain change & \raggedright tiles, one scanner & \centering $-0.78$\newline {\tiny[$-0.93$, $-0.47$]} & $-0.71$ & $\mathbf{-0.66}$ \tabularnewline\addlinespace[3pt]
\raggedright Slide-mean offset between scanners / patient spread & \raggedright paired scans & \centering $-0.73$\newline {\tiny[$-0.92$, $-0.30$]} & $-0.74$ & $-0.64$ \tabularnewline\addlinespace[3pt]
\raggedright Cross-scanner same-patient retrieval (slide) & \raggedright paired scans & \centering $-0.55$\newline {\tiny[$-0.80$, $-0.11$]} & $-0.62$ & $-0.63$ \tabularnewline\addlinespace[3pt]
\raggedright Cross-scanner same-patient retrieval (tile kNN) & \raggedright paired scans & \centering $-0.41$\newline {\tiny[$-0.77$, $0.11$]} & $-0.36$ & $-0.22$ \tabularnewline\addlinespace[3pt]
\raggedright Scanner probe, tiles (accuracy) & \raggedright scanner-labelled tiles & \centering $-0.60$\newline {\tiny[$-0.84$, $-0.16$]} & $-0.51$ & $-0.41$ \tabularnewline\addlinespace[3pt]
\raggedright Scanner probe, slide means (accuracy) & \raggedright scanner-labelled slides & \centering $-0.45$\newline {\tiny[$-0.79$, $-0.02$]} & $-0.44$ & $-0.10$ \tabularnewline\addlinespace[3pt]
\bottomrule
\end{tabular}
\end{table}

\begin{table}[!t]
\centering
\caption{Internal benchmark with three aggregators for all 22 encoder rows, including per-slide Macenko stain
normalisation (stain norm.) of three base encoders; protocol, 12 settings and $n=303$ as in Table~\ref{tab:ccf}. C: median C-index on the
training scanner; $\kappa$: median over settings; Sig.: settings with significant risk-group separation on the new scanner (log-rank,
BH-FDR $<0.05$ over the 12 settings of each encoder and aggregator). Bold: best per column. Point estimates; encoders sharing a base model
are not independent. Shaded: the adaptation. $^\dagger$Published robustness fine-tunes.}
\label{tab:aggregators}
\tiny
\setlength{\tabcolsep}{2.2pt}
\begin{tabular}{@{}lccccccccc@{}}
\toprule
 & \multicolumn{3}{c}{ABMIL} & \multicolumn{3}{c}{Mean pooling} & \multicolumn{3}{c}{PANTHER} \\
\cmidrule(lr){2-4}\cmidrule(lr){5-7}\cmidrule(l){8-10}
Encoder & C $\blacktriangle$ & $\kappa$ $\blacktriangle$ & Sig. $\blacktriangle$
 & C $\blacktriangle$ & $\kappa$ $\blacktriangle$ & Sig. $\blacktriangle$
 & C $\blacktriangle$ & $\kappa$ $\blacktriangle$ & Sig. $\blacktriangle$ \\
\midrule
\multicolumn{10}{@{}l}{\textit{Reference}} \\
ResNet50 (ImageNet) & 0.57 & 0.65 & 0/12 & 0.62 & 0.59 & 11/12 & 0.63 & 0.74 & \textbf{12/12}  \\
\midrule
\multicolumn{10}{@{}l}{\textit{Public pathology FMs}} \\
H-optimus-0 & 0.61 & 0.17 & 0/12 & 0.58 & 0.50 & 0/12 & 0.63 & 0.50 & 9/12  \\
Virchow2 & 0.61 & 0.36 & 2/12 & 0.60 & 0.54 & 1/12 & 0.61 & 0.55 & 7/12  \\
CONCH v1.5 (VLM) & \textbf{0.64} & \textbf{0.80} & \textbf{12/12} & 0.61 & 0.74 & \textbf{12/12} & \textbf{0.65} & 0.66 & \textbf{12/12}  \\
KEEP (VLM) & 0.57 & 0.11 & 0/12 & 0.60 & 0.57 & 0/12 & 0.61 & 0.75 & 11/12  \\
MUSK (VLM) & 0.62 & 0.18 & 0/12 & 0.61 & 0.49 & 7/12 & 0.63 & 0.51 & 8/12  \\
Phaet$^\dagger$ & \textbf{0.64} & 0.44 & 8/12 & 0.62 & 0.51 & 10/12 & 0.61 & 0.66 & 10/12  \\
Mascaret$^\dagger$ & 0.63 & 0.78 & \textbf{12/12} & 0.62 & \textbf{0.77} & \textbf{12/12} & 0.61 & 0.77 & 7/12  \\
SPECTRA$^\dagger$ & 0.63 & 0.74 & \textbf{12/12} & \textbf{0.63} & \textbf{0.77} & \textbf{12/12} & 0.60 & \textbf{0.81} & 6/12  \\
\midrule
\multicolumn{10}{@{}l}{\textit{Public pathology FMs and our label-free adaptation}} \\
UNI2-h & 0.60 & 0.00 & 0/12 & 0.56 & 0.31 & 0/12 & 0.61 & 0.35 & 1/12  \\
\rowcolor{ourshade}
\quad $+$ ours & 0.62 & 0.21 & 2/12 & 0.58 & 0.47 & 0/12 & 0.62 & 0.62 & 7/12  \\
\addlinespace[2pt]
Phikon-v2 & 0.59 & 0.00 & 0/12 & 0.57 & 0.22 & 0/12 & 0.58 & 0.29 & 0/12  \\
\rowcolor{ourshade}
\quad $+$ ours & 0.59 & 0.02 & 0/12 & 0.58 & 0.37 & 0/12 & 0.60 & 0.53 & 8/12  \\
\addlinespace[2pt]
H0-mini & 0.62 & 0.35 & 3/12 & 0.58 & 0.49 & 0/12 & 0.62 & 0.45 & 7/12  \\
\quad $+$ stain norm. & 0.62 & 0.47 & 5/12 & 0.58 & 0.53 & 0/12 & 0.62 & 0.57 & 9/12  \\
\rowcolor{ourshade}
\quad $+$ ours & 0.63 & 0.74 & 10/12 & 0.58 & 0.62 & 2/12 & 0.61 & 0.62 & 7/12  \\
\addlinespace[2pt]
H-optimus-1 & 0.63 & 0.26 & 2/12 & 0.58 & 0.45 & 0/12 & 0.63 & 0.57 & 7/12  \\
\quad $+$ stain norm. & 0.62 & 0.29 & 0/12 & 0.58 & 0.45 & 0/12 & 0.63 & 0.54 & \textbf{12/12}  \\
\rowcolor{ourshade}
\quad $+$ ours & 0.63 & 0.79 & 11/12 & 0.58 & 0.69 & 0/12 & 0.64 & 0.70 & 11/12  \\
\addlinespace[2pt]
Midnight-12k & \textbf{0.64} & 0.30 & 4/12 & 0.60 & 0.43 & 6/12 & 0.59 & 0.43 & 1/12  \\
\quad $+$ stain norm. & 0.62 & 0.29 & 1/12 & 0.60 & 0.49 & 5/12 & 0.57 & 0.40 & 0/12  \\
\rowcolor{ourshade}
\quad $+$ ours (Verista) & 0.63 & \textbf{0.80} & \textbf{12/12} & 0.61 & \textbf{0.77} & \textbf{12/12} & 0.60 & 0.72 & 9/12  \\
\bottomrule
\end{tabular}
\end{table}

\begin{table}[!t]
\centering
\caption{Three fine-tuning seeds of the adaptation (internal cohort, 12 settings); folds, aggregator seeds and tiles are fixed.
ABMIL $\kappa$ per seed and mean\,$\pm$\,SD over seeds; ABMIL median absolute risk shift $|\Delta|$ (training-score SD); $\kappa$ for mean
pooling and PANTHER. Point estimates; Table~\ref{tab:ccf} reports the first seed.}
\label{tab:seeds}
\scriptsize
\setlength{\tabcolsep}{3.5pt}
\begin{tabular}{@{}lccccc@{}}
\toprule
 & \multicolumn{2}{c}{ABMIL $\kappa$ $\blacktriangle$} & ABMIL $|\Delta|$ $\blacktriangledown$ & Mean $\kappa$ $\blacktriangle$ & PANTHER $\kappa$ $\blacktriangle$ \\
\cmidrule(lr){2-3}
Encoder & per seed & mean\,$\pm$\,SD & mean\,$\pm$\,SD & mean\,$\pm$\,SD & mean\,$\pm$\,SD \\
\midrule

Midnight-12k $+$ ours (Verista) & 0.80 / 0.79 / 0.79 & 0.79\,$\pm$\,0.01 & 0.16\,$\pm$\,0.01 & 0.76\,$\pm$\,0.00 & 0.71\,$\pm$\,0.02  \\

UNI2-h $+$ ours & 0.21 / 0.19 / 0.21 & 0.20\,$\pm$\,0.01 & 1.12\,$\pm$\,0.03 & 0.47\,$\pm$\,0.01 & 0.61\,$\pm$\,0.01  \\

Phikon-v2 $+$ ours & 0.02 / 0.02 / 0.02 & 0.02\,$\pm$\,0.00 & 2.13\,$\pm$\,0.01 & 0.38\,$\pm$\,0.01 & 0.53\,$\pm$\,0.00  \\

H0-mini $+$ ours & 0.74 / 0.72 / 0.73 & 0.73\,$\pm$\,0.01 & 0.20\,$\pm$\,0.01 & 0.62\,$\pm$\,0.00 & 0.62\,$\pm$\,0.01  \\

H-optimus-1 $+$ ours & 0.79 / 0.79 / 0.80 & 0.79\,$\pm$\,0.01 & 0.17\,$\pm$\,0.01 & 0.69\,$\pm$\,0.00 & 0.71\,$\pm$\,0.01  \\
\bottomrule
\end{tabular}
\end{table}

\begin{table}[!t]
\centering
\caption{Ablation of the stain-normalised target on SCORPION (480 tissue samples, each scanned on five scanners): the student
matches the teacher's features of the Macenko-normalised tile (ours) or of the un-normalised tile, all else identical. kNN bias as in
Sec.~\ref{sec:screen}; mixed top-1: top-1 patch retrieval with a mixed-scanner gallery. One training seed per base encoder.}
\label{tab:clean}
\scriptsize
\setlength{\tabcolsep}{4pt}
\begin{tabular}{@{}lcccccc@{}}
\toprule
 & \multicolumn{3}{c}{kNN bias $\blacktriangledown$} & \multicolumn{3}{c}{Mixed top-1 $\blacktriangle$} \\
\cmidrule(lr){2-4}\cmidrule(l){5-7}
Backbone & Base & Un-norm. & Macenko & Base & Un-norm. & Macenko \\
\midrule
Midnight-12k & 0.742 & 0.314 & \cellcolor{ourshade}0.286 & 0.182 & 0.557 & \cellcolor{ourshade}0.714 \\
H-optimus-1 & 0.660 & 0.392 & \cellcolor{ourshade}0.366 & 0.907 & 0.979 & \cellcolor{ourshade}0.982 \\
H0-mini & 0.693 & 0.447 & \cellcolor{ourshade}0.434 & 0.868 & 0.938 & \cellcolor{ourshade}0.945 \\
UNI2-h & 0.833 & 0.493 & \cellcolor{ourshade}0.475 & 0.845 & 0.979 & \cellcolor{ourshade}0.979 \\
Phikon-v2 & 0.977 & 0.723 & \cellcolor{ourshade}0.690 & 0.088 & 0.629 & \cellcolor{ourshade}0.693 \\
\bottomrule
\end{tabular}
\end{table}

\begin{table}[!tbp]
\centering
\caption{Cross-scanner agreement $\kappa$ (ABMIL, median over the 12 settings) when the cutoff is moved from
the median to other quantiles of the fold model's training scores. The 50\% column is the cutoff used in the main text.}
\label{tab:thr}
\scriptsize
\setlength{\tabcolsep}{4pt}
\begin{tabular}{@{}lccccc@{}}
\toprule
Encoder ($\kappa$ $\blacktriangle$) & 25\% & 33\% & 50\% & 67\% & 75\% \\
\midrule
\multicolumn{6}{@{}l}{\textit{Reference}} \\
ResNet50 (ImageNet) & 0.64 & 0.64 & 0.65 & 0.64 & 0.62 \\
\midrule
\multicolumn{6}{@{}l}{\textit{Public pathology FMs}} \\
H-optimus-0 & 0.08 & 0.11 & 0.17 & 0.22 & 0.22 \\
Virchow2 & 0.20 & 0.26 & 0.36 & 0.36 & 0.35 \\
CONCH v1.5 (VLM) & 0.77 & 0.78 & 0.80 & 0.80 & 0.79 \\
KEEP (VLM) & 0.06 & 0.07 & 0.11 & 0.14 & 0.18 \\
MUSK (VLM) & 0.07 & 0.11 & 0.18 & 0.22 & 0.23 \\
Phaet$^\dagger$ & 0.33 & 0.38 & 0.44 & 0.42 & 0.41 \\
Mascaret$^\dagger$ & 0.77 & 0.79 & 0.78 & 0.80 & 0.79 \\
SPECTRA$^\dagger$ & 0.70 & 0.73 & 0.74 & 0.76 & 0.75 \\
\midrule
\multicolumn{6}{@{}l}{\textit{Public pathology FMs and our label-free adaptation}} \\
UNI2-h & 0.00 & 0.00 & 0.00 & 0.01 & 0.01 \\
\rowcolor{ourshade}
\quad $+$ ours & 0.08 & 0.12 & 0.21 & 0.27 & 0.28 \\
\addlinespace[2pt]
Phikon-v2 & 0.00 & 0.00 & 0.00 & 0.00 & 0.00 \\
\rowcolor{ourshade}
\quad $+$ ours & 0.01 & 0.01 & 0.02 & 0.04 & 0.05 \\
\addlinespace[2pt]
H0-mini & 0.24 & 0.27 & 0.35 & 0.35 & 0.36 \\
\quad $+$ stain norm. & 0.35 & 0.40 & 0.47 & 0.51 & 0.50 \\
\rowcolor{ourshade}
\quad $+$ ours & 0.66 & 0.69 & 0.74 & 0.74 & 0.74 \\
\addlinespace[2pt]
H-optimus-1 & 0.12 & 0.16 & 0.26 & 0.33 & 0.33 \\
\quad $+$ stain norm. & 0.21 & 0.25 & 0.29 & 0.33 & 0.33 \\
\rowcolor{ourshade}
\quad $+$ ours & 0.69 & 0.74 & 0.79 & 0.78 & 0.76 \\
\addlinespace[2pt]
Midnight-12k & 0.20 & 0.23 & 0.30 & 0.31 & 0.31 \\
\quad $+$ stain norm. & 0.20 & 0.26 & 0.29 & 0.32 & 0.31 \\
\rowcolor{ourshade}
\quad $+$ ours (Verista) & 0.78 & 0.81 & 0.80 & 0.78 & 0.79 \\
\bottomrule
\end{tabular}
\end{table}

\begin{table}[!t]
\centering
\caption{Paired differences in cross-scanner agreement $\kappa$ (ABMIL, median over the 12 settings). Both sides are evaluated on the
same bootstrap resamples of the 303 patients (2,000 resamples), so the interval is for the difference; differences are computed before rounding. Verista against other
encoders with stable decisions. $^\dagger$Published robustness fine-tunes.}
\label{tab:paired}
\scriptsize
\setlength{\tabcolsep}{4pt}
\begin{tabular}{@{}lccc@{}}
\toprule
Comparison & $\kappa$ reference $\blacktriangle$ & $\kappa$ ours $\blacktriangle$ & Difference $\blacktriangle$ [95\% CI] \\
\midrule
CONCH v1.5 & 0.80 & 0.80 & +0.00\,{\tiny[-0.03, +0.03]} \\
SPECTRA$^\dagger$ & 0.74 & 0.80 & +0.07\,{\tiny[+0.03, +0.09]} \\
Mascaret$^\dagger$ & 0.78 & 0.80 & +0.02\,{\tiny[-0.01, +0.05]} \\
\bottomrule
\end{tabular}
\end{table}

\begin{table}[!tbp]
\centering
\caption{Missing clinical data in the external adjusted analysis (5-year DFS, ABMIL). Stage is missing in 77 of 243 patients
(age in 33, sex in 1). Complete cases ($n=166$): median follow-up 66 months,
5-year DFS event probability 24\%; incomplete ($n=77$): 40 months, 35\%
(estimated as in Table~\ref{tab:cohort}).
HR$_{\text{cc}}$: adjusted hazard ratio of the risk group in complete cases; HR$_{\text{ind}}$: all 243 patients with
missing-data indicators (median over 6 settings).}
\label{tab:miss}
\scriptsize
\setlength{\tabcolsep}{6pt}
\begin{tabular}{@{}lcc@{}}
\toprule
Encoder & HR$_{\text{cc}}$ & HR$_{\text{ind}}$ \\
\midrule
Midnight-12k & 2.35 & 2.67 \\
\rowcolor{ourshade}
\quad $+$ ours (Verista) & 2.28 & 2.48 \\
Mascaret$^\dagger$ & 2.10 & 2.31 \\
SPECTRA$^\dagger$ & 2.16 & 2.42 \\
CONCH v1.5 (VLM) & 1.48 & 1.65 \\
\bottomrule
\end{tabular}
\end{table}

\begin{table}[!tbp]
\centering
\caption{External adjusted analysis with smoking status and with multiple imputation (5-year DFS, ABMIL). Cell: median adjusted HR
of the risk group over the 6 settings, with the number of settings with adjusted $p<0.05$ out of those with an estimate (at least 10
patients per risk group) in parentheses. Complete cases: stage (I vs II--IV), age and sex ($n=166$, as in the main text); $+$ smoking (ever
vs never; $n=165$). Imputed: the same covariates for all 243 patients, 20 data sets by chained equations (linear for age, logistic
otherwise; predictors include the event indicator, Nelson--Aalen cumulative hazard and risk group), pooled by Rubin's rules; values
assumed missing at random. Pack-years are not recorded for never smokers and are not used.}
\label{tab:mi}
\scriptsize
\setlength{\tabcolsep}{4pt}
\begin{tabular}{@{}lcccc@{}}
\toprule
 & \multicolumn{2}{c}{Complete cases} & \multicolumn{2}{c}{Imputed, all 243} \\
\cmidrule(lr){2-3}\cmidrule(l){4-5}
Encoder & Stage, age, sex & $+$ smoking & Stage, age, sex & $+$ smoking \\
\midrule
Midnight-12k & 2.35 (1/4) & 2.40 (1/4) & 2.70 (2/5) & 2.73 (2/5) \\
\rowcolor{ourshade}
\quad $+$ ours (Verista) & 2.28 (2/6) & 2.39 (2/6) & 2.64 (6/6) & 2.81 (6/6) \\
\midrule
Mascaret$^\dagger$ & 2.10 (1/6) & 2.12 (2/6) & 2.47 (4/6) & 2.54 (4/6) \\
SPECTRA$^\dagger$ & 2.16 (1/6) & 2.23 (1/6) & 2.57 (6/6) & 2.68 (6/6) \\
CONCH v1.5 (VLM) & 1.48 (0/6) & 1.50 (0/6) & 1.69 (0/6) & 1.71 (0/6) \\
\midrule
UNI2-h & 3.12 (2/2) & 3.12 (2/2) & 2.77 (2/2) & 2.77 (2/2) \\
\rowcolor{ourshade}
\quad $+$ ours & 8.00 (2/2) & 8.31 (2/2) & 2.88 (2/2) & 2.96 (2/2) \\
Phikon-v2 & 3.60 (1/2) & 3.64 (1/2) & 2.09 (1/3) & 1.97 (1/3) \\
\rowcolor{ourshade}
\quad $+$ ours & 1.43 (0/2) & 1.44 (0/2) & 1.80 (0/2) & 1.80 (0/2) \\
\bottomrule
\end{tabular}
\end{table}

\begin{table}[!t]
\centering
\caption{External results per setting (5-year DFS, ABMIL, five-model ensemble, training cutoff), the medians of Table~\ref{tab:ext}
and Sec.~\ref{sec:extval} unpooled. Training: internal scanner of the survival models; test: external scan. High\%: patients called high
risk; groups: patients/events, low then high risk ($n=243$); HR: Cox, high vs low, with 95\% CI ($^{*}$: log-rank significant after
BH-FDR); cc events and adjusted HR: complete cases ($n=166$), adjusted for stage, age and sex ($^{*}$: $p<0.05$); ``--'': not estimable
(fewer than 10 patients or no events in a group). $\kappa$: agreement of the ensemble's Philips and Ventana risk groups for that
training scanner, with 95\% patient-bootstrap CI.}
\label{tab:ext_settings}
\scriptsize
\setlength{\tabcolsep}{3pt}
\begin{tabular}{@{}llcccccc@{}}
\toprule
Training & Test & High\% & Groups (low\,\,high) & HR & cc events & Adjusted HR & $\kappa$ $\blacktriangle$ \\
\midrule
\multicolumn{8}{@{}l}{\textit{Midnight-12k}} \\
\quad Hamamatsu & Philips & 95 & 12/1 \,\, 231/52 & 3.40 [0.47, 24.62] & 1/34 & -- & 0.51 [0.33, 0.68] \\
\quad  & Ventana & 87 & 32/1 \,\, 211/52 & 8.70 [1.20, 62.95]$^{*}$ & 1/34 & 4.77 [0.63, 36.15] &  \\
\quad Philips & Philips & 69 & 75/8 \,\, 168/45 & 2.88 [1.36, 6.11]$^{*}$ & 6/29 & 2.32 [0.95, 5.65] & 0.02 [0.00, 0.06] \\
\quad  & Ventana & 100 & 1/0 \,\, 242/53 & -- & 0/35 & -- &  \\
\quad Ventana & Philips & 82 & 44/4 \,\, 199/49 & 2.90 [1.05, 8.05]$^{*}$ & 3/32 & 1.66 [0.49, 5.62] & 0.41 [0.31, 0.50] \\
\quad  & Ventana & 53 & 113/12 \,\, 130/41 & 3.33 [1.75, 6.35]$^{*}$ & 9/26 & 2.38 [1.09, 5.19]$^{*}$ &  \\
\addlinespace
\multicolumn{8}{@{}l}{\textit{Verista}} \\
\quad Hamamatsu & Philips & 63 & 89/11 \,\, 154/42 & 2.46 [1.27, 4.78]$^{*}$ & 9/26 & 1.50 [0.68, 3.30] & 0.84 [0.76, 0.90] \\
\quad  & Ventana & 68 & 77/9 \,\, 166/44 & 2.54 [1.24, 5.21]$^{*}$ & 7/28 & 1.72 [0.74, 4.00] &  \\
\quad Philips & Philips & 67 & 81/9 \,\, 162/44 & 2.71 [1.32, 5.56]$^{*}$ & 7/28 & 1.89 [0.81, 4.40] & 0.61 [0.50, 0.71] \\
\quad  & Ventana & 81 & 47/3 \,\, 196/50 & 4.49 [1.40, 14.41]$^{*}$ & 2/33 & 3.90 [0.93, 16.37] &  \\
\quad Ventana & Philips & 69 & 76/7 \,\, 167/46 & 3.37 [1.52, 7.48]$^{*}$ & 5/30 & 2.94 [1.13, 7.60]$^{*}$ & 0.83 [0.75, 0.90] \\
\quad  & Ventana & 71 & 71/7 \,\, 172/46 & 3.01 [1.36, 6.68]$^{*}$ & 5/30 & 2.68 [1.03, 6.93]$^{*}$ &  \\
\bottomrule
\end{tabular}
\end{table}

\begin{table}[!t]
\centering
\caption{Choosing the width of the indeterminate band (internal cohort, Verista, ABMIL, all calls of the 12 settings pooled).
Top: share of calls and of calls that change risk group between scanners, by distance $|m|$ of the margin from the cutoff on the scan in
hand. Bottom: for a band $|m|<w$, patients set aside as indeterminate, and flip rate and $\kappa$ among the rest (pooled, so $\kappa$ at
$w=0$ differs from the median over settings, 0.80, in Table~\ref{tab:ccf}). The main text uses $w=0.25$ (Sec.~\ref{sec:extval}).}
\label{tab:band}
\scriptsize
\setlength{\tabcolsep}{5pt}
\begin{tabular}{@{}lccccc@{}}
\toprule
$|m|$ & $<0.1$ & 0.1--0.25 & 0.25--0.5 & 0.5--1 & $\geq1$ \\
\midrule
Share of calls (\%) & 10 & 15 & 22 & 30 & 23 \\
Calls that flip (\%) $\blacktriangledown$ & 42 & 27 & 13 & 3 & 2 \\
\bottomrule
\end{tabular}

\vspace{4pt}
\begin{tabular}{@{}lcccc@{}}
\toprule
Band width $w$ & 0 & 0.1 & 0.25 & 0.5 \\
\midrule
Set aside as indeterminate (\%) & 0 & 10 & 25 & 47 \\
Flip rate among the rest (\%) $\blacktriangledown$ & 12.6 & 9.3 & 5.7 & 2.7 \\
$\kappa$ among the rest $\blacktriangle$ & 0.75 & 0.81 & 0.88 & 0.94 \\
\bottomrule
\end{tabular}
\end{table}

\begin{table}[!t]
\centering
\caption{Outcome-free test-time fixes against the adaptation on the external cohort (5-year DFS, ABMIL; models as in
Table~\ref{tab:ext}, survival model unchanged). Base: the public FM. Align: each external scanner's features re-centred,
$x-\mu_{\text{new}}+\mu_{\text{train}}$. Re-thr.: cutoff replaced by the median score on that scanner. Both use all 243 unlabelled slides of
the scanner. $+$ ours: the adaptation, training cutoff, no test-time fix. $\kappa$: per fold model, median over the five fold models and
3 training scanners (Sec.~\ref{sec:extval}); High\% as in Table~\ref{tab:ext}, 50\% by construction with re-thresholding.}
\label{tab:align}
\small
\setlength{\tabcolsep}{4pt}
\begin{tabular}{@{}lccccccc@{}}
\toprule
& \multicolumn{4}{c}{$\kappa$ $\blacktriangle$} & \multicolumn{3}{c}{High\%} \\
\cmidrule(lr){2-5}\cmidrule(l){6-8}
Encoder & Base & Align & Re-thr. & $+$ ours & Base & Align & $+$ ours \\
\midrule
Midnight-12k & 0.44 & 0.74 & 0.75 & 0.86 & 84 & 40 & 69 \\
H-optimus-1 & 0.19 & 0.70 & 0.72 & 0.74 & 76 & 36 & 50 \\
H0-mini & 0.82 & 0.87 & 0.87 & 0.83 & 86 & 49 & 76 \\
UNI2-h & 0.00 & 0.49 & 0.64 & 0.06 & 100 & 65 & 98 \\
Phikon-v2 & 0.10 & 0.69 & 0.67 & 0.20 & 98 & 67 & 99 \\
\bottomrule
\end{tabular}
\end{table}

\begin{table*}[!t]
\centering
\caption{The eraser (LEACE) against test-time re-centring and the adaptation on the external cohort (5-year DFS; models trained
on the internal scanners). Base: the public FM. $+$align5: each external scanner's features re-centred on 5 unlabelled slides,
$x-\mu_{5}+\mu_{\text{train}}$. LEACE: rank-2 linear concept eraser of the scanner label, fitted once on internal tiles and frozen; survival models
retrained on erased internal features (Sec.~\ref{app:leace}). Ours: the adaptation. All arms are scored on the same slides: in each of 20
draws, the 5 calibration slides per external scanner are dropped from every arm. $\kappa$: per fold model, median over the five fold models
and 3 training scanners (Sec.~\ref{sec:extval}), then over draws (range over draws at most 0.07 for fixed arms, up to 0.69 for $+$align5); High\% as in Table~\ref{tab:ext}. Bold: highest $\kappa$ in the row.}
\label{tab:leace}
\small
\setlength{\tabcolsep}{4pt}
\begin{tabular}{@{}lccccccccc@{}}
\toprule
& \multicolumn{6}{c}{$\kappa$ $\blacktriangle$} & \multicolumn{3}{c}{High\%} \\
\cmidrule(lr){2-7}\cmidrule(l){8-10}
Encoder & Base & $+$align5 & LEACE & LEACE$+$align5 & Ours & Ours$+$align5 & Base & LEACE & Ours \\
\midrule
\multicolumn{10}{@{}l}{\textit{ABMIL}} \\
\quad Midnight-12k & 0.44 & 0.62 & 0.58 & 0.59 & \textbf{0.85} & 0.59 & 84 & 56 & 68 \\
\quad H-optimus-1 & 0.19 & 0.68 & 0.70 & 0.66 & 0.74 & \textbf{0.77} & 76 & 59 & 50 \\
\quad H0-mini & 0.82 & 0.69 & 0.80 & 0.73 & \textbf{0.83} & 0.73 & 86 & 77 & 76 \\
\quad UNI2-h & 0.00 & 0.41 & 0.52 & 0.49 & 0.07 & \textbf{0.62} & 100 & 80 & 98 \\
\quad Phikon-v2 & 0.10 & 0.55 & 0.64 & 0.62 & 0.20 & \textbf{0.65} & 98 & 88 & 99 \\
\addlinespace
\multicolumn{10}{@{}l}{\textit{Mean pooling}} \\
\quad Midnight-12k & 0.38 & 0.50 & 0.59 & 0.52 & \textbf{0.76} & 0.64 & 49 & 44 & 56 \\
\quad H-optimus-1 & 0.50 & 0.51 & 0.61 & 0.52 & \textbf{0.66} & 0.58 & 36 & 33 & 36 \\
\quad H0-mini & 0.68 & 0.60 & \textbf{0.78} & 0.57 & 0.64 & 0.55 & 52 & 49 & 49 \\
\quad UNI2-h & 0.13 & 0.44 & 0.52 & 0.43 & 0.44 & \textbf{0.54} & 33 & 35 & 42 \\
\quad Phikon-v2 & 0.11 & 0.40 & 0.42 & 0.39 & 0.52 & \textbf{0.55} & 59 & 41 & 40 \\
\addlinespace
\multicolumn{10}{@{}l}{\textit{PANTHER}} \\
\quad Midnight-12k & 0.39 & 0.49 & 0.51 & 0.51 & \textbf{0.70} & 0.69 & 48 & 42 & 44 \\
\quad H-optimus-1 & 0.60 & 0.62 & 0.68 & 0.65 & 0.68 & \textbf{0.69} & 47 & 47 & 43 \\
\quad H0-mini & 0.32 & 0.55 & \textbf{0.65} & 0.58 & 0.57 & 0.61 & 54 & 55 & 53 \\
\quad UNI2-h & 0.46 & 0.52 & 0.54 & 0.45 & 0.62 & \textbf{0.66} & 46 & 48 & 40 \\
\quad Phikon-v2 & 0.28 & 0.46 & 0.55 & 0.53 & \textbf{0.66} & 0.65 & 62 & 59 & 56 \\
\bottomrule
\end{tabular}
\end{table*}

\begin{table}[!t]
\centering
\caption{Why the adaptation did not restore UNI2-h and Phikon-v2 (internal cohort). Drift: $1-\cos$ between a tile's embedding
before and after a simulated scanner change (the adaptation's scanner simulation; 1,600 tiles; Sec.~\ref{sec:screen}). kNN bias on the
full screen sample and on a 60-patient sample (3 scanners $\times$ 16 tiles) with tiles as read, low-passed ($2\times$
downsample--upsample; removes fine texture) or in greyscale (removes colour); the smaller sample gives lower values, so compare within a
row. Risk shift (training-score SD) and $\kappa$: ABMIL, median over 12 settings.}
\label{tab:why}
\scriptsize
\setlength{\tabcolsep}{4pt}
\begin{tabular}{@{}lccccccc@{}}
\toprule
 & Drift & kNN bias & \multicolumn{3}{c}{kNN bias, 60-patient sample $\blacktriangledown$} & Risk shift & \\
\cmidrule(lr){4-6}
Encoder & $\blacktriangledown$ & $\blacktriangledown$ & as read & low-pass & greyscale & (SD) $\blacktriangledown$ & $\kappa$ $\blacktriangle$ \\
\midrule
UNI2-h & 0.098 & 0.99 & 0.97 & 0.90 & 0.91 & 3.44 & 0.00 \\
\quad $+$ ours & 0.012 & 0.84 & 0.66 & 0.46 & \textbf{0.32} & 1.10 & 0.21 \\
Phikon-v2 & 0.171 & 0.98 & 0.93 & 0.92 & 0.94 & 4.26 & 0.00 \\
\quad $+$ ours & 0.026 & 0.90 & 0.74 & 0.74 & \textbf{0.41} & 2.15 & 0.02 \\
\midrule
Midnight-12k & 0.139 & 0.85 & 0.63 & 0.57 & 0.60 & 1.00 & 0.30 \\
\quad $+$ ours (Verista) & 0.011 & 0.35 & 0.16 & 0.21 & 0.11 & 0.16 & 0.80 \\
H-optimus-1 & 0.099 & 0.84 & 0.68 & 0.62 & 0.50 & 0.97 & 0.26 \\
\quad $+$ ours & 0.009 & 0.33 & 0.20 & 0.22 & 0.23 & 0.17 & 0.79 \\
\bottomrule
\end{tabular}
\end{table}

\section{Supplementary figures}
\label{app:figures}
\begin{figure}[!t]
\centering
\includegraphics[width=\textwidth,height=0.9\textheight,keepaspectratio]{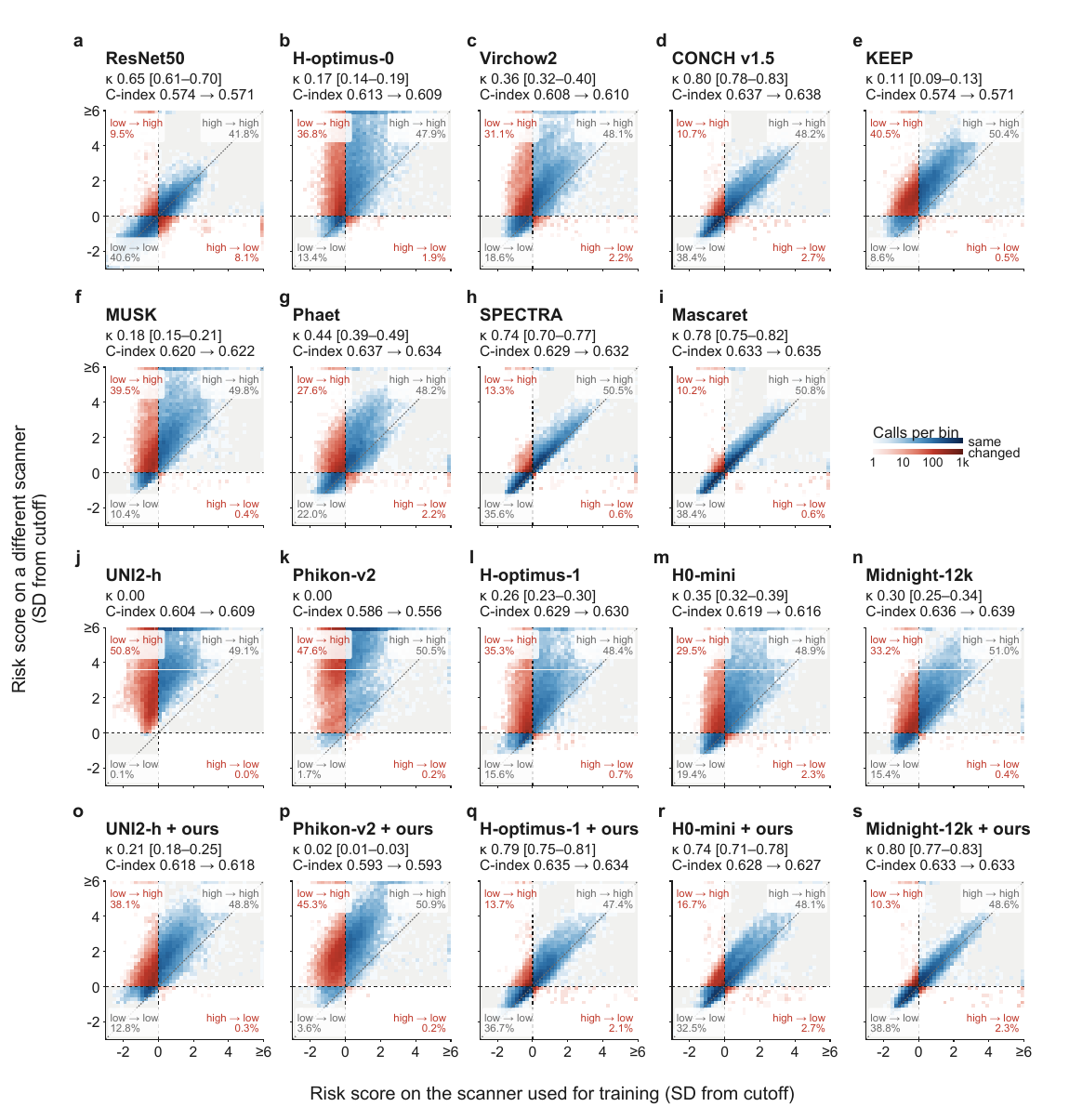}
\caption{Same glass, different risk group for all 19 encoders of Table~\ref{tab:ccf} (internal cohort, ABMIL), in the format of Fig.~\ref{fig:fail}, with one shading scale for all panels. Rows 1--2: the ImageNet ResNet50, public FMs, vision--language models and the published robustness fine-tunes (Phaet of Phikon-v2; SPECTRA and Mascaret of Midnight-12k), with the colour key; row 3: the five base encoders; row 4: the same after the adaptation (panel s: Verista).}
\label{fig:allenc}
\end{figure}

\begin{figure}[!t]
\centering
\includegraphics[width=\textwidth]{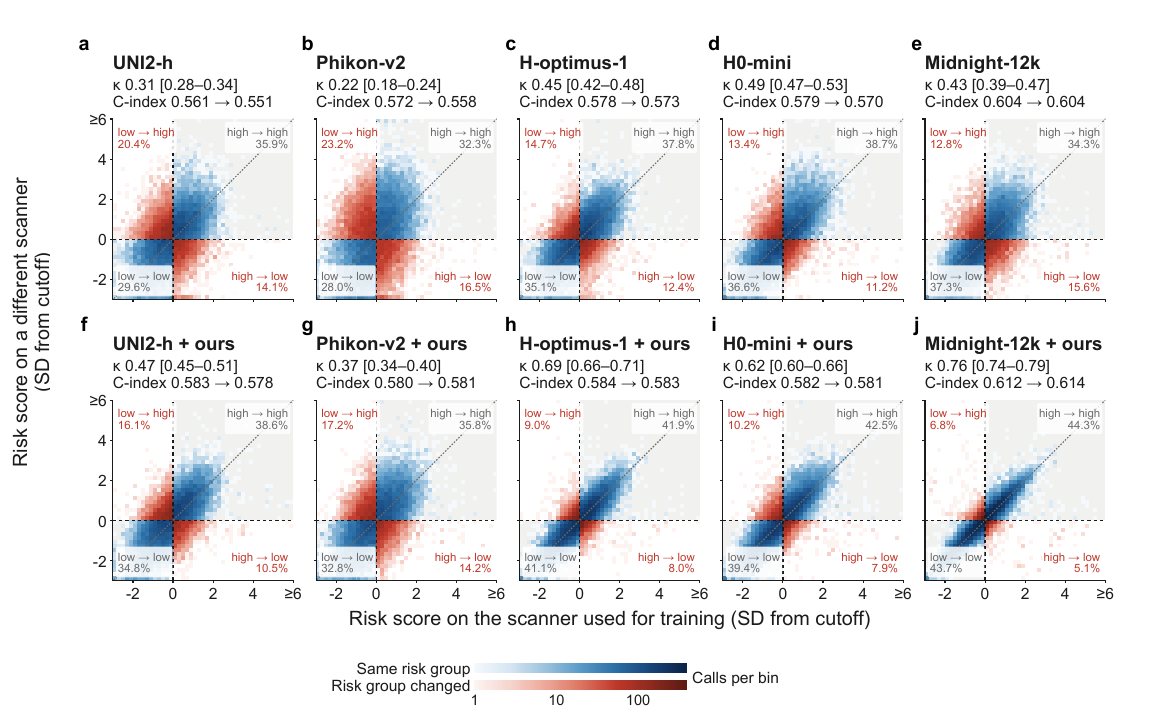}
\caption{Same glass, different risk group with mean pooling (internal cohort), in the format of Fig.~\ref{fig:fail}. Top row: public FMs; bottom row: the same encoders after the adaptation.}
\label{fig:fail_mean}
\end{figure}

\begin{figure}[!t]
\centering
\includegraphics[width=\textwidth]{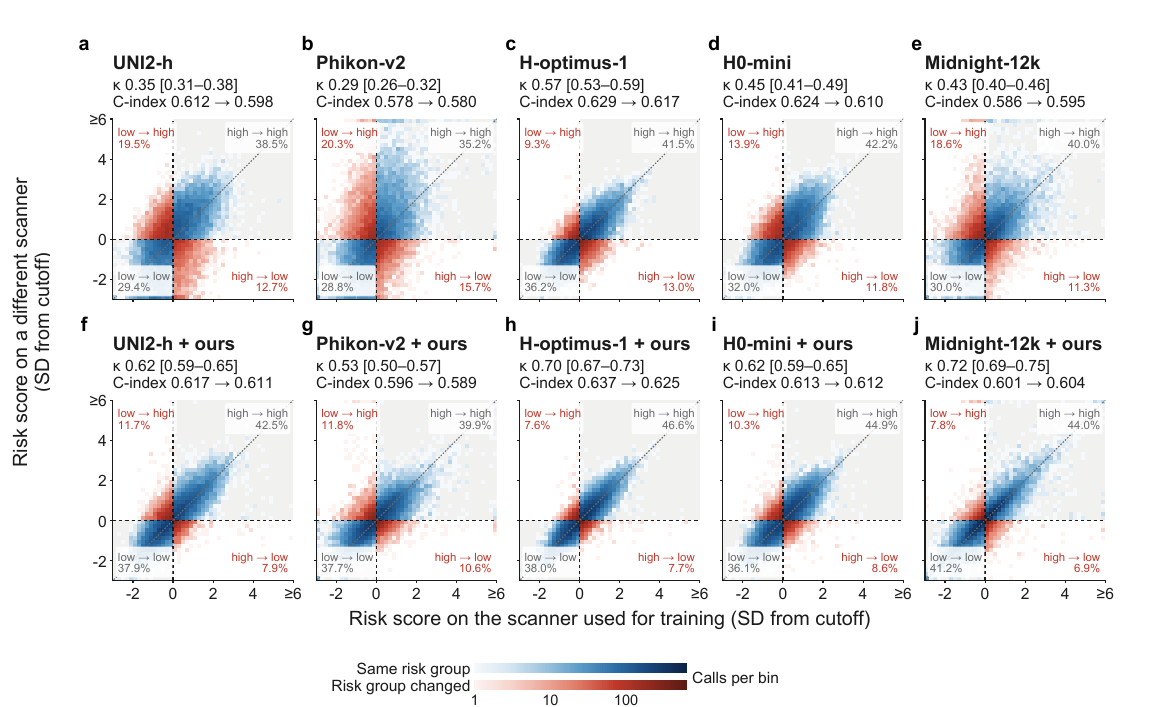}
\caption{Same glass, different risk group with PANTHER (internal cohort), in the format of Fig.~\ref{fig:fail}. Top row: public FMs; bottom row: the same encoders after the adaptation.}
\label{fig:fail_panther}
\end{figure}

\begin{figure}[!t]
\centering
\includegraphics[width=\textwidth,height=0.9\textheight,keepaspectratio]{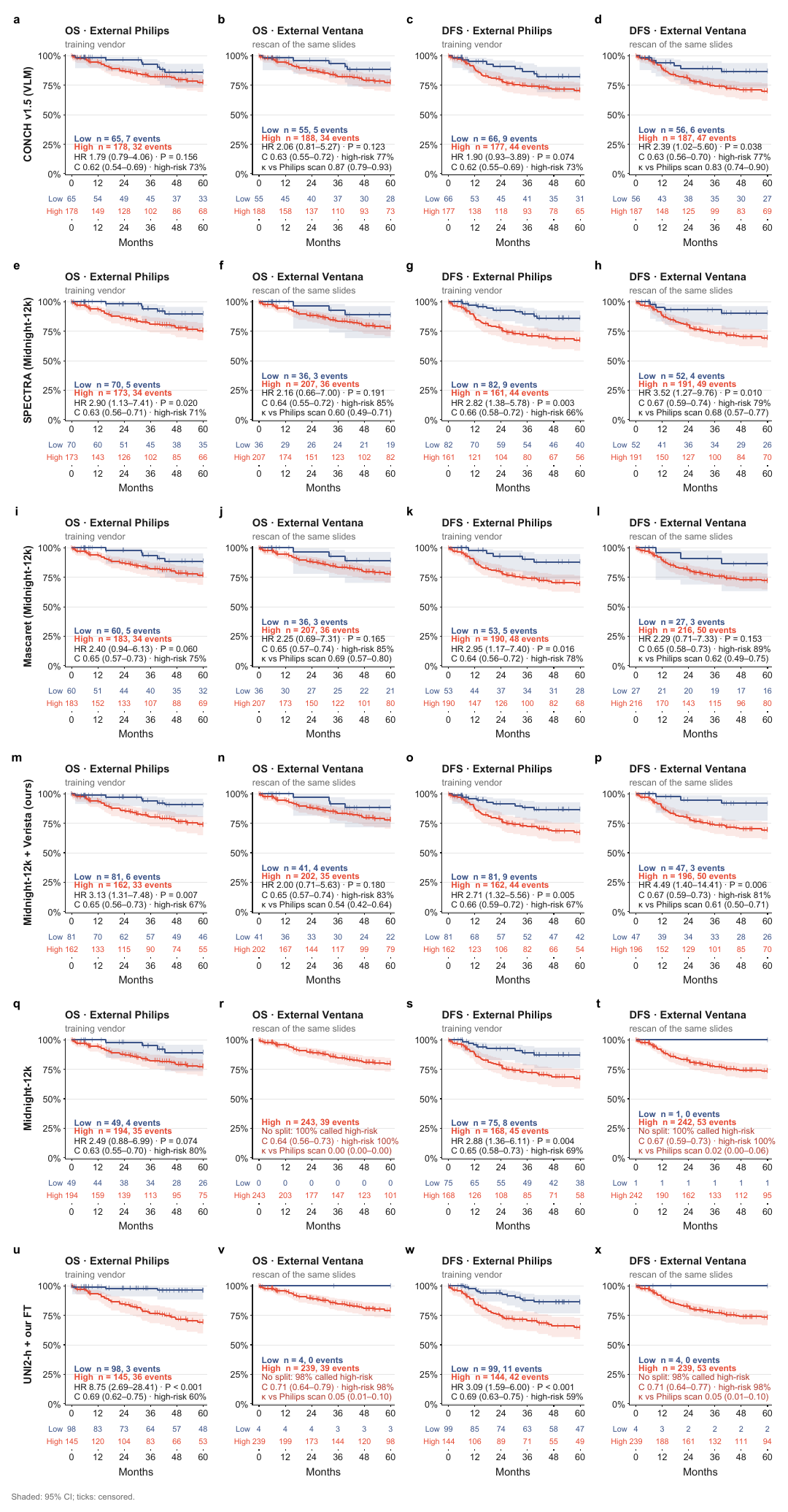}
\caption{Kaplan--Meier curves for further encoders on the external cohort, set up as in Fig.~\ref{fig:ext} (ABMIL ensemble trained on the internal Philips scans, 5-year censoring). Rows: CONCH v1.5, SPECTRA, Mascaret, Verista, Midnight-12k, and UNI2-h with the adaptation. Columns: OS and DFS, each on the external Philips scan (training vendor) and on the Ventana scan of the same glass.}
\label{fig:km_unc}
\end{figure}

\begin{figure}[!t]
\centering
\includegraphics[width=\textwidth]{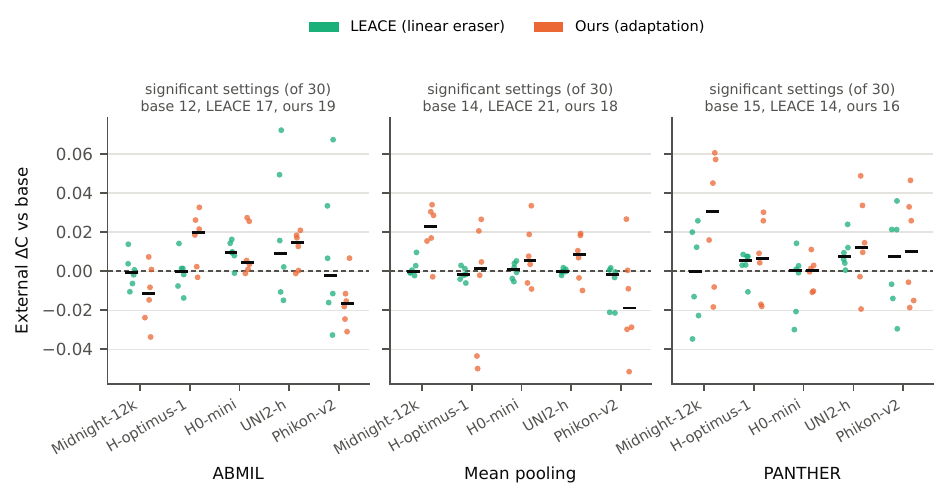}
\caption{External discrimination of the two routes of Fig.~\ref{fig:agg_gain} (5-year DFS): change in ensemble C-index against the base encoder, one dot per setting (3 internal training $\times$ 2 external scanners); bar: median; dashed line: no change. Header: settings with significant risk-group separation (log-rank, BH-FDR within each encoder and route over both endpoints and all three aggregators), summed over the five base encoders.}
\label{fig:routes_dc}
\end{figure}

\begin{figure}[!t]
\centering
\includegraphics[width=0.92\textwidth]{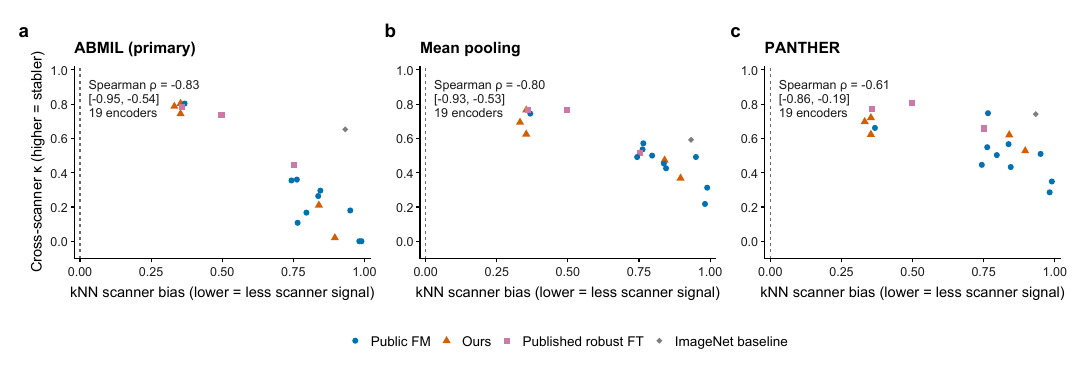}
\caption{kNN scanner bias against cross-scanner $\kappa$ (median over 12 settings) for each aggregator (internal cohort; one dot per encoder, 19 encoders): (a)~ABMIL (primary, pre-specified), (b)~mean pooling, (c)~PANTHER. Spearman $\rho$ with 95\% encoder-bootstrap CI.}
\label{fig:screen_aggs}
\end{figure}

\end{document}